\documentclass[11pt]{article}
\usepackage[preprint]{acl}

\usepackage{times}
\usepackage{latexsym}
\usepackage[T1]{fontenc}
\usepackage[utf8]{inputenc}
\usepackage{microtype}
\usepackage{inconsolata}
\usepackage{graphicx}
\usepackage{xurl}         

\usepackage{booktabs}      
\usepackage{amsmath}       
\usepackage{amsfonts}
\usepackage{amssymb}
\usepackage{xspace}
\usepackage{subcaption}    
\usepackage{multirow}      
\usepackage{makecell}      
\usepackage{tabularx}      
\usepackage{array}         

\usepackage{enumitem}        
\usepackage[most]{tcolorbox} 
\usepackage{listings}        
\usepackage{soul}            
\tcbuselibrary{breakable,skins}
\tcbset{breakable}           

\lstdefinelanguage{json}{
    basicstyle={\normalsize\ttfamily},
    showstringspaces=false,breaklines=true,breakatwhitespace=false,
    frame=none,tabsize=2}

\newcommand{\methodn}{SceneAlign\xspace}
\newcommand{\benchmarkn}{SceneBench\xspace}
\newcommand{\proseit}[1]{\textnormal{\itshape #1}}

\definecolor{structcolor}{HTML}{1B4F72}
\definecolor{actioncolor}{HTML}{6C3483}
\definecolor{spatialcolor}{HTML}{1E8449}
\definecolor{promptcolor}{HTML}{B9770E}
\definecolor{observercolor}{HTML}{2471A3}
\definecolor{judgecolor}{HTML}{C0392B}
\definecolor{feedbackcolor}{HTML}{E74C3C}
\definecolor{diffaddcolor}{HTML}{27AE60}
\definecolor{diffdelcolor}{HTML}{E74C3C}

\title{Evaluating and Optimizing Scene Constraints in Video Generation}
\author{%
\mdseries
Wenhao Che\textsuperscript{1,$\dagger$},
Bolun Chu\textsuperscript{1,$\dagger$},
Haolang Lu\textsuperscript{1},
Guoshun Nan\textsuperscript{1,*},\\
Junning Liu\textsuperscript{1},
Yuanlong Yu\textsuperscript{2,3},
Jialin Zhuang\textsuperscript{1}\\[0.45em]
\textsuperscript{1}Beijing University of Posts and Telecommunications, Beijing, China\\
\textsuperscript{2}Institute of Computing Technology, Chinese Academy of Sciences, Beijing, China\\
\textsuperscript{3}University of Chinese Academy of Sciences, Beijing, China\\
\textsuperscript{$\dagger$}Equal contribution.
\textsuperscript{*}Corresponding author: Guoshun Nan (jackcwh@bupt.edu.cn)}

\hypersetup{
pdftitle={Evaluating and Optimizing Scene Constraints in Video Generation},
pdfauthor={Wenhao Che, Bolun Chu, Haolang Lu, Guoshun Nan, Junning Liu, Yuanlong Yu, Jialin Zhuang},
pdfsubject={Text-to-video generation; scene constraints; benchmark; prompt optimization},
pdfkeywords={text-to-video generation, scene constraints, benchmark, structured specifications, multi-agent systems}
}

\begin{document}
\maketitle

\begin{abstract}
Text-to-video models often generate visually convincing videos that nonetheless
fail to satisfy the scene conditions implied by the prompt: objects change identity, events
occur in the wrong order, or actions produce no coherent outcome. We study this
gap as constraint fidelity and introduce SceneBench, a benchmark that converts a
generation goal into atomic, evidence-based checks over scene composition,
dynamics, and presentation. SceneBench separates the collection of visual
evidence from the decision on each constraint, enabling diagnostic rather than
purely holistic evaluation. We also present SceneAlign, a training-free and
model-agnostic method that represents a goal as a structured scene
specification, searches over alternative specifications with proxy guidance,
and refines them using feedback from generated videos. The specification
optimized on a single source generator is transferred unchanged to four
additional generators. Across five generators, SceneAlign raises the
five-dimension macro-average from 0.616 to 0.737, with the largest gains on
constraints involving state transitions, event order, and causal outcomes. The
improvements are uneven: motion quality and some previously satisfied
constraints can regress. These results position structured scene specifications
as a practical interface between language-level goals and verifiable video
behavior.
\end{abstract}

\section{Introduction}
\label{sec:intro}

Text-to-video (T2V) generation can synthesize visually convincing scenes
\cite{liu2024sora,singer2022make,brooks2024video,hong2023cogvideo}, but visual
realism does not ensure that the depicted events satisfy the generation goal.
Benchmarks expose failures in compositional binding, temporal structure and
physical commonsense \cite{Sun_2025_CVPR,bansal2026videophy}.
A plausible video may still change an object's identity, open a gate before its
trigger, or show an effect without the required action.

We study these failures as violations of \textbf{scene constraints}: conditions
on object state, event progression and visual presentation that must hold for a
goal to be realized. For example, ``liquid overflowing from a container'' implies
that the container fills before overflow begins, rather than merely requiring
liquid outside it. Turning such implicit conditions into explicit checks serves
two purposes. It identifies which part of scene evolution fails and provides
localized feedback for repairing the generation specification.

We introduce \benchmarkn and \methodn to connect evaluation with this form of
constraint-guided optimization. SceneBench organizes scene composition, dynamics
and presentation into atomic checklist items. SceneAlign searches structured
specifications of entities, actions and spatial layout, assembles a prompt from
them, and uses video feedback to refine the components responsible for failures.
The resulting specification can then be applied unchanged to another generator.
Our central question is whether this source-side optimization improves
constraint satisfaction on transfer generators with one target video per prompt.

The paper makes three contributions:
\begin{itemize}
  \item \textbf{A scene-constraint evaluation protocol.} SceneBench provides a
  two-level taxonomy, parameterized templates and weighted, evidence-based
  Observer--Judge evaluation. The templates can instantiate $6{,}075$ goals
  across seven task families. The evaluator is frozen before scoring Wan2.2 and
  HappyHorse, making them held-out targets for evaluator development.
  \item \textbf{Structured specification optimization and transfer.} SceneAlign
  combines proxy-guided MCTS with video-grounded calibration. Its specifications
  improve the five-dimension macro-average across all five generators. The
  largest generator-level gains occur on Seedance~2.0 ($+0.214$) and Wan2.2
  ($+0.200$), while the specifications transfer unchanged from the source generator.
  \item \textbf{Cross-judge validation and diagnostic analysis.} StepFun
  \texttt{step-3.7-flash} provides a cross-family check of SceneAlign--Plain
  contrasts. Agreement in generator$\times$method mean ranks is high
  ($\tau=0.93$), with moderate item-level agreement ($\kappa=0.49$).
  Paired uncertainty, repeated evaluation and component analyses delimit the
  conclusions that can be drawn from automatic scores.
\end{itemize}

We will release the evaluation implementation, benchmark prompts and checklists,
and result-generation scripts upon publication. Generated videos and evaluation
logs are not included in the release. The claims concern the evaluated template
families and generator-level aggregate scores; they do not imply improvement on
every prompt or dimension.

\section{Related Work}

\subsection{Video Generation Benchmarks}
T2V evaluation has expanded from aggregate fidelity and alignment to decoupled
perceptual, temporal and semantic dimensions
\cite{Huang_2024_CVPR,Liu_2024_CVPR,NEURIPS2023_c481049f}.
T2V-CompBench targets compositional binding \cite{Sun_2025_CVPR}; VideoTetris
and ChronoMagic-Bench study compositional generation and metamorphic temporal
change \cite{NEURIPS2024_345208bd,NEURIPS2024_25b9960c}. ETVA uses fine-grained
question generation and answering \cite{guan2025etva}, while VideoPhy-2 and
VBench-2.0 emphasize physical commonsense and intrinsic faithfulness
\cite{bansal2026videophy,zheng2025vbench2}.

SceneBench complements these protocols with a fixed, weighted checklist for each
scene goal and an observation schema matched to its conditions. Each decision
carries evidence and can request local re-observation, allowing the same
constraint representation to support both diagnosis and optimization. The
contribution is this connection between scene-state, event and presentation
checks and repair of a structured specification. We also use VBench and
T2V-CompBench as external measurements (Sec.~\ref{sec:empirical}).

\subsection{Multi-Agent and Structured Generation}
GenMAC decomposes compositional generation into specialized agents and iterative
refinement \cite{huang2024genmaccompositionaltexttovideogeneration}.
Related systems extend agent-based planning and correction to complex scenes
\cite{yang2026scmapr,feng2026newton}, within a broader generate--critique--revise
literature \cite{fang2025comprehensivesurveyselfevolvingai}.
SceneAlign uses this general scaffolding to search a hierarchical specification:
structure, action, spatial layout and prompt assembly form separate stages.
Proxy-guided MCTS explores alternatives before video generation; video feedback
then identifies components for repair. This design provides a structured
optimization interface, while the experiments test its transfer as a complete
method rather than attributing gains to any individual component.

\subsection{Test-Time Prompt Optimization}
Promptist learns a preference-aligned image-prompt rewriter \cite{hao2023optimizing}.
Prompt-A-Video and VPO train prompt optimizers using video-oriented rewards and
preference alignment \cite{ji2025prompt,cheng2025vpo}; RAPO adds retrieval
\cite{gao2025rapo}. Other work uses test-time sampling
\cite{liu2025videot1}, VLM-guided refinement \cite{liu2025selfrefine}, or specialized
prompt optimization for visual effects \cite{zhao2026pflow}. PhyT2V combines
physics reasoning with iterative video feedback \cite{Xue_2025_CVPR}.

Our experiment compares prompts produced by Promptist, Prompt-A-Video
and PhyT2V with SceneAlign specifications on the same target generators.
The transfer comparison concerns these prompt-producing settings at one target
video per prompt; it does not reproduce every original method's full optimization
budget. SceneAlign's distinctive representation makes scene conditions explicit
and repairs them through video feedback before transfer. Separating its internal
verifier from the reported evaluator also permits auditing whether optimization
and evaluation agree about candidate quality.

\section{Evaluating Scene Constraints in Video Generation}

\begin{figure*}[t]
    \centering
    \includegraphics[width=\linewidth]{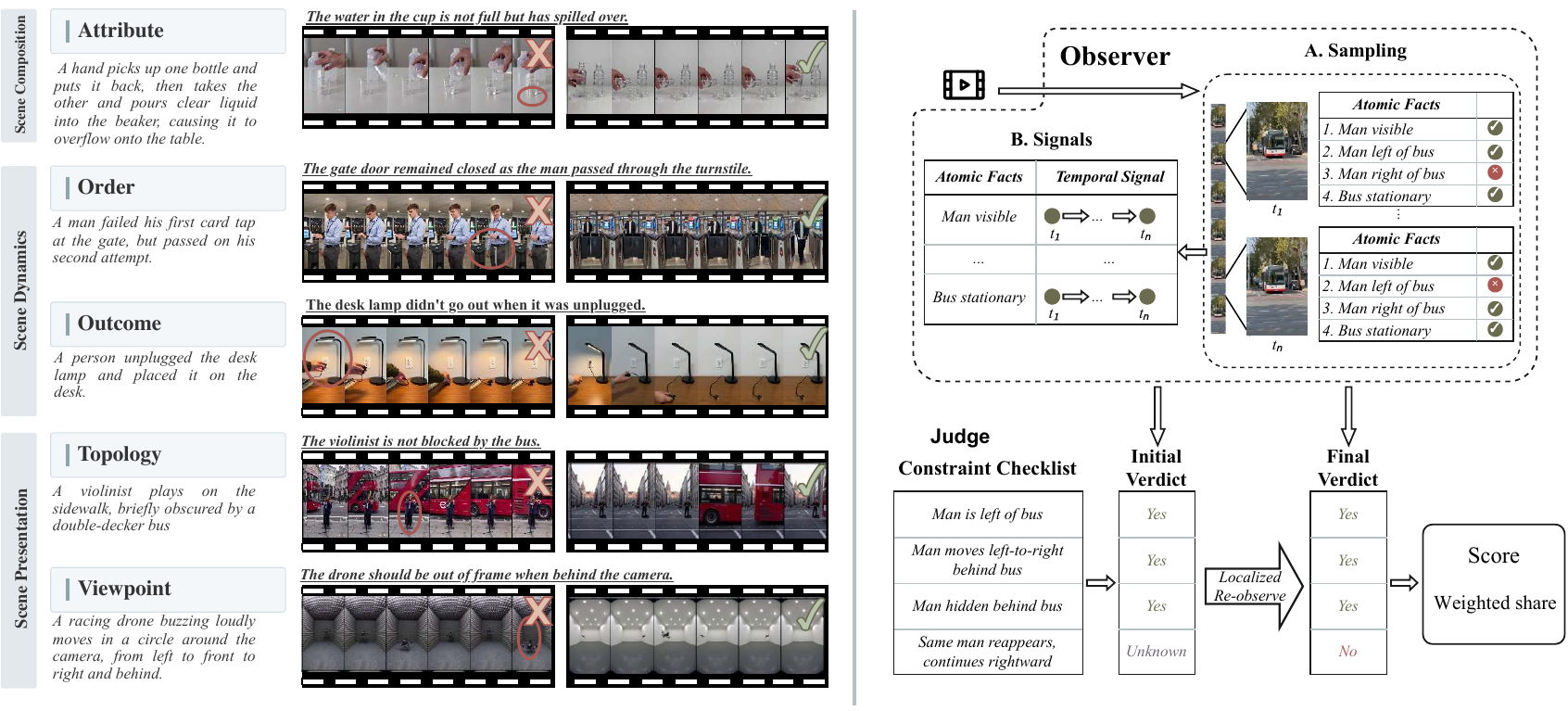}
    \caption{
    Overview of \benchmarkn.
    \textbf{Left:} the two-level constraint taxonomy with representative dataset
    instances. Each row is one scoring dimension: the text states the goal and the
    condition a correct video must satisfy, and the timestrip shows the characteristic
    failure mode of current generators.
    \textbf{Right:} the constraint-aware evaluation protocol. An Observer extracts
    temporally ordered evidence from sampled frames, a Judge decides each checklist
    item independently, decisive items that remain unclear are re-observed locally at
    higher frame rate, and the score is the weighted share of satisfied items.
    }
    \label{fig:dataset}
\end{figure*}

\subsection{Video as Scene-Constrained Observation}
\label{sec:problem_formulation}

To evaluate scene consistency, we view a generated video as a sequence of
observations of a scene evolving over time. A generator consumes a goal $g$ and
produces frames $x_{1:T}$, where each frame observes a latent scene state $S_t$
from a viewpoint $V_t$:
\begin{equation}
x_t = \mathcal{O}(S_t,V_t),
\qquad
(S_{1:T},V_{1:T}) \sim p(\cdot \mid g),
\label{eq:scene_observation}
\end{equation}
which separates how the scene evolves from how it is presented. A video is
scene-consistent when all frames are explained by one scene trajectory satisfying the
constraints implied by $g$; those constraints act on state, evolution and observation
alike, which motivates scene composition, dynamics, and presentation.

\subsection{Scene Constraint Taxonomy}
\label{sec:constraint_taxonomy}

Based on the three constraint targets, we organize scene constraints into three
categories, each decomposed into verifiable axes.

\noindent\textbf{Scene Composition} constrains each scene state $S_t$: required
entities must exist and stay identifiable (\textit{Entity}), their properties must be
established and preserved (\textit{Attribute}), and spatial or functional relations
must hold (\textit{Relation}). \textbf{Scene Dynamics} constrains the transition
$S_t\!\to\!S_{t+1}$: required actions and state changes must occur
(\textit{Event}), in the intended order (\textit{Order}), with the expected results
(\textit{Outcome}). \textbf{Scene Presentation} constrains the mapping to observable
frames under $V_t$: layout, relative position, visibility and occlusion consistency
(\textit{Topology}), and consistency of apparent motion and relations with the
specified reference frame (\textit{Viewpoint}). Entity, Relation and Event remain supporting conditions rather than scored
axes, so a score always states which of the five scored axes it covers.

\subsection{SceneBench: Benchmark and Evaluation}

To operationalize the scene constraints defined in Sec.~3.2, we construct \benchmarkn from a structured dataset and a constraint-aware evaluation agent: the dataset instantiates constraints into evaluation tasks, and the agent verifies whether generated videos satisfy them.



\begin{figure*}[t]
    \centering
    \includegraphics[width=\linewidth]{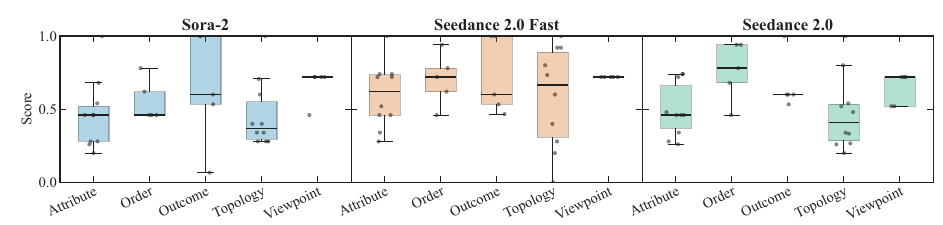}
    \caption{Per-dimension SceneBench constraint-satisfaction scores of the unmodified
    prompts on three generators; boxes span the interquartile range, black lines mark medians, whiskers extend to
    the most extreme scores within $1.5$ interquartile ranges, and dots show all prompts.}
    \label{fig:bench_performance}
\end{figure*}

\noindent\textbf{Benchmark Construction.}
SceneBench adopts a two-level dimension--template design: a dimension specifies
the type of constraint, and a template is a reusable pattern for testing it. Each
instance is $\tau=(g,\mathcal{C}_{\tau},\mathcal{F}_{\tau})$, where $g$ is the
generation goal, $\mathcal{C}_{\tau}=\{c_i\}$ the conditions a correct video must
satisfy, and $\mathcal{F}_{\tau}$ the observable fields needed to verify them.
Templates are parameterized over entities, attributes, actions and scene
configurations. SceneBench spans seven template families and a capacity of
$6{,}075$ parameterized goals. Table~\ref{tab:bench_scale} in the appendix reports this
design-space capacity; method and cross-judge comparisons use matched goal sets
unless a subset is specified.

\noindent\textbf{Constraint-Aware Evaluation.}
Given a generated video $v$, an Observer extracts the predefined fields from
globally sampled frames, re-samples locally when a decisive event or state stays
unclear, and aggregates them into temporally ordered evidence $e_{\tau}$; a Judge
then decides each constraint independently, $\hat{y}_i\in\{0,1\}$ with supporting
reason $r_i$, within a fixed verification budget, and the final score is the
weighted proportion of satisfied constraints,
\begin{gather}
    v \xrightarrow{\operatorname{Observer}(\mathcal{F}_{\tau})} e_{\tau}
        \xrightarrow{\operatorname{Judge}(\mathcal{C}_{\tau})}
        \{(\hat{y}_i,r_i)\}_{i=1}^{|\mathcal{C}_{\tau}|},
\label{eq:observation_judgment}\\
    s_{\mathrm{scene}}(v,\tau)
=
\frac{\sum_{i} w_i\,\hat{y}_i}
     {\sum_{i} w_i},
\qquad w_i>0,
\label{eq:scene_constraint_score}
\end{gather}
where $w_i$ is the checklist weight of item $c_i$ (core items carry $80\%$ of the
total checklist weight). Unlike an overall perceptual-quality
score, $s_{\mathrm{scene}}$ measures explicit violations of the intended scene
evolution rather than perceptual quality, and per-item outcomes provide diagnostic feedback. SceneAlign applies an analogous
checklist protocol with its own internal verifier; the frozen evaluator is used
only to report results.

\subsection{Empirical Results}

Figure~\ref{fig:bench_performance} reports per-dimension score distributions of the
unmodified prompts for three generators. The pattern is consistent
across backbones: \textit{Attribute} (mean $0.52$, range $0.46$--$0.60$) and
\textit{Topology} (mean $0.51$, as low as $0.46$ on Sora-2) are the weakest dimensions,
while \textit{Order}, \textit{Outcome} and \textit{Viewpoint} all average above $0.67$.
Attribute persistence and occlusion-aware spatial reasoning are the least
reliably satisfied families in this sample, motivating explicit checks for
scene evolution alongside visual realism.

\section{Optimizing Scene Constraints in Video Generation}
\label{sec:method}

\begin{figure*}[t]
    \centering
    \includegraphics[
        width=0.88\textwidth,
        trim=0 12mm 0 0,
        clip
    ]{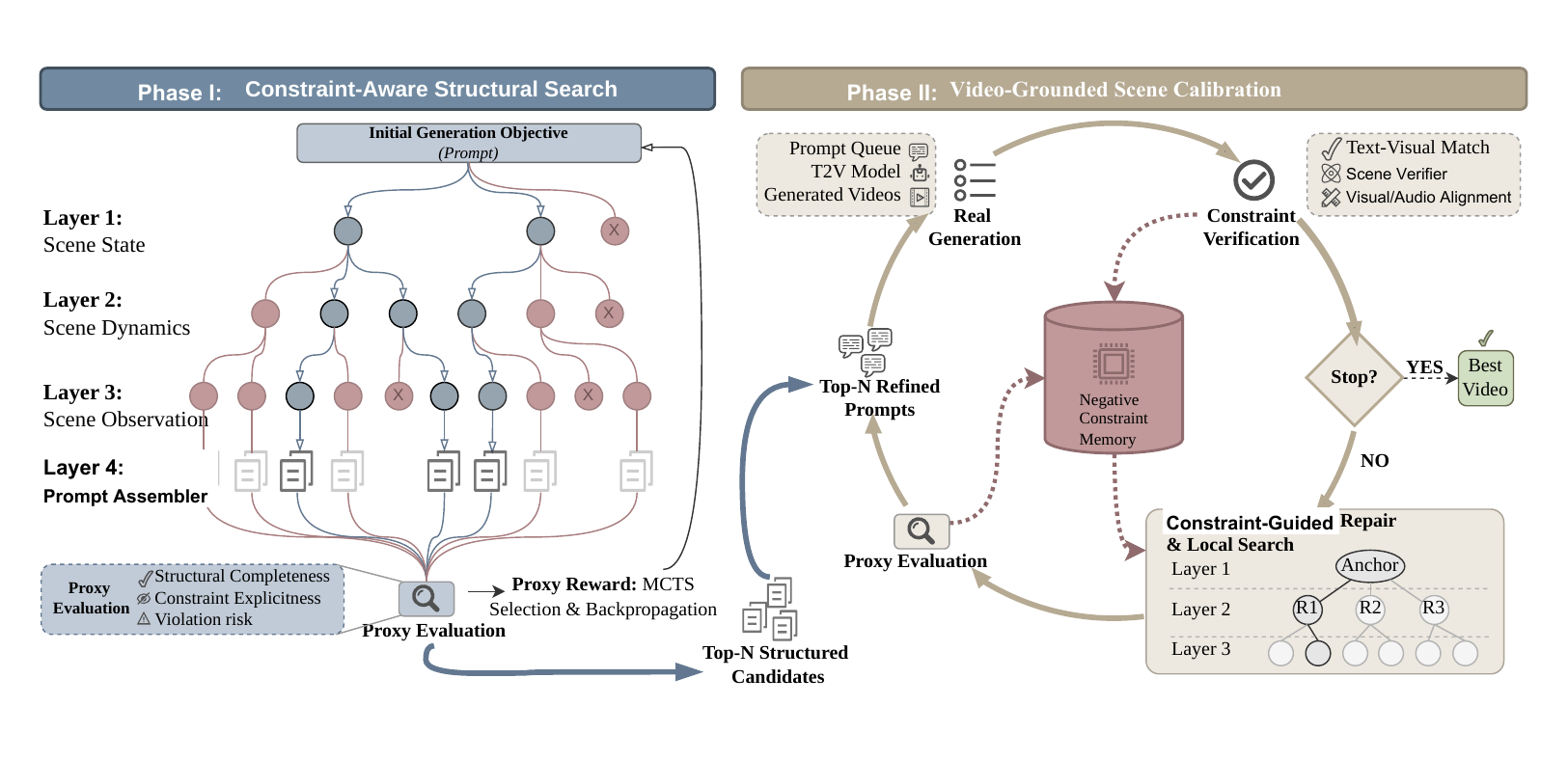}
    \caption{Overview of SceneAlign. Phase I performs proxy-guided structural search, while Phase II uses real video verification and memory-guided local repair to refine candidates.}
    \label{fig:method}
\end{figure*}
\subsection{Scene-Constrained Optimization Framework}
\label{sec:scene_constrained_optimization}

SceneAlign optimizes a structured scene
specification $z\in\mathcal{Z}$ that explicitly represents the scene state, scene
dynamics and scene observation; the Prompt Assembler renders $z$ as the
textual prompt $p$ consumed by the target generator $G$:
\begin{equation}
p=\operatorname{Prompt}(z),
\qquad
v=G(p).
\label{eq:scenealign_generation}
\end{equation}
The prompt is thus only the interface to the video model; search and refinement
happen in specification space. We seek the specification whose generated video
maximally satisfies the scene constraints implied by the goal $g$:
\begin{equation}
z^{*}
=
\arg\max_{z\in\mathcal{Z}}
s_{\mathrm{truth}}
\bigl(
G(\operatorname{Prompt}(z));g
\bigr),
\label{eq:scenealign_objective}
\end{equation}
where $s_{\mathrm{truth}}$ denotes the verification score of the generated
video. Directly optimizing Eq.~\eqref{eq:scenealign_objective} is expensive,
as each evaluation requires both video generation and multimodal
verification. SceneAlign therefore separates the optimization into two
phases. Phase~I efficiently explores $\mathcal{Z}$ through proxy-guided
structural search and retains promising candidates. Phase~II performs real
video generation and iteratively repairs the specification components
responsible for verified constraint violations. SceneAlign takes a generation goal and verifiable checklist as input;
SceneBench supplies the goals and checks used in this study.

\subsection{Phase I: Constraint-Aware Structural Search}
\label{sec:structural_search}

\noindent\textbf{Hierarchical Specification Construction.}
Rewriting the whole textual prompt couples scene content, temporal evolution, and
visual presentation in one operation, so established constraints are hard to
preserve while exploring alternatives. We therefore build $z$ hierarchically:
the Structure Agent fixes entities, attributes, quantities, relations and required
states; conditioned on it, the Action Agent expands the temporal process into
ordered actions, preconditions, transitions and expected outcomes; the Spatial
Agent then decides viewpoint, layout, occlusion and motion constraints; and the
Prompt Assembler renders the result as $p$. Each stage conditions on both $g$
and the specification built so far; later agents are instructed to preserve
upstream constraints.

\noindent\textbf{MCTS over Partial Specifications.}
A search-tree node is a partially constructed specification and an expansion
proposes an alternative completion for the current stage, so a root-to-leaf path
yields a complete $z$ with its assembled prompt. Because each stage admits several
plausible realizations, enumerating combinations is impractical; we use Monte
Carlo Tree Search to spend the budget on promising branches through repeated
selection, expansion, proxy evaluation, and backpropagation. Complete specifications
are scored by a lightweight proxy,
\begin{equation}
\begin{aligned}
s_{\mathrm{proxy}}(z;g)
={}&
w_{\mathrm{logic}}s_{\mathrm{logic}}(z)
+
w_{\mathrm{visual}}s_{\mathrm{visual}}(z)
\\
&+
w_{\mathrm{cons}}s_{\mathrm{cons}}(z;g),
\end{aligned}
\label{eq:proxy_reward}
\end{equation}
where $s_{\mathrm{logic}}$ measures the completeness and logical validity of
the scene evolution, $s_{\mathrm{visual}}$ estimates potential visible
contradictions using lightweight proxy evaluation, and
$s_{\mathrm{cons}}$ measures both fidelity to the explicit requirements in
$g$ and internal consistency among the constructed constraints. The combined
$s_{\mathrm{proxy}}$ is used consistently as the reward for complete paths,
the value backpropagated during MCTS, and the criterion for candidate ranking.

After the predefined search budget is exhausted, the top-$N$ complete
specifications ranked by $s_{\mathrm{proxy}}$ are passed to Phase~II.
Phase~I thus performs low-cost exploration of the structured specification
space, while real video generation and the verification score
$s_{\mathrm{truth}}$ are reserved for identifying and correcting errors that
cannot be reliably captured by the proxy evaluation.

\begin{table*}[t]
\centering
\small
\setlength{\tabcolsep}{0.6mm}
\renewcommand{\arraystretch}{1.05}
\begin{tabular*}{\textwidth}{@{\extracolsep{\fill}} l c|cc|cc|cc|cc|cc|c @{}}
\toprule[1.5pt]
\textbf{Method} & \textbf{Generator} & \multicolumn{2}{c|}{\textbf{Attr.}} & \multicolumn{2}{c|}{\textbf{Order}} & \multicolumn{2}{c|}{\textbf{Out.}} & \multicolumn{2}{c|}{\textbf{Topo.}} & \multicolumn{2}{c|}{\textbf{View.}} & \textbf{Overall} \\
\cmidrule(lr){3-4}\cmidrule(lr){5-6}\cmidrule(lr){7-8}\cmidrule(lr){9-10}\cmidrule(lr){11-12}
& & Score & $\Delta$ & Score & $\Delta$ & Score & $\Delta$ & Score & $\Delta$ & Score & $\Delta$ & Macro \\
\midrule
Plain & \multirow{5}{*}[-0.2ex]{\rotatebox{90}{\parbox{1.6cm}{\centering\footnotesize Sora-2}}} & 0.46 & +0.00 & 0.56 & +0.00 & \textbf{0.64} & +0.00 & 0.46 & +0.00 & 0.67 & +0.00 & \underline{0.558} \\
Promptist &  & 0.28 & -0.18 & 0.46 & -0.10 & 0.45 & -0.19 & 0.48 & +0.02 & \underline{0.68} & +0.01 & 0.470 \\
P-A-V &  & 0.33 & -0.13 & \textbf{0.64} & +0.08 & 0.48 & -0.16 & 0.40 & -0.06 & \textbf{0.72} & +0.05 & 0.514 \\
PhyT2V &  & \underline{0.51} & +0.05 & 0.52 & -0.04 & 0.52 & -0.12 & \underline{0.52} & +0.06 & 0.60 & -0.07 & 0.534 \\
Ours &  & \textbf{0.61} & +0.15 & \underline{0.57} & +0.01 & \underline{0.56} & -0.08 & \textbf{0.63} & +0.17 & \underline{0.68} & +0.01 & \textbf{0.610} \\
\midrule\midrule
Plain & \multirow{5}{*}[-0.2ex]{\rotatebox{90}{\parbox{1.6cm}{\centering\footnotesize Seedance 2.0 Fast}}} & \underline{0.60} & +0.00 & \textbf{0.70} & +0.00 & 0.72 & +0.00 & 0.59 & +0.00 & \underline{0.72} & +0.00 & \underline{0.666} \\
Promptist &  & 0.29 & -0.31 & 0.50 & -0.20 & 0.44 & -0.28 & 0.67 & +0.08 & 0.55 & -0.17 & 0.490 \\
P-A-V &  & 0.45 & -0.15 & \underline{0.65} & -0.05 & \underline{0.75} & +0.03 & 0.58 & -0.01 & 0.64 & -0.08 & 0.614 \\
PhyT2V &  & 0.42 & -0.18 & 0.64 & -0.06 & 0.69 & -0.03 & \underline{0.75} & +0.16 & 0.58 & -0.14 & 0.616 \\
Ours &  & \textbf{0.65} & +0.05 & \underline{0.65} & -0.05 & \textbf{0.92} & +0.20 & \textbf{0.91} & +0.32 & \textbf{0.75} & +0.03 & \textbf{0.776} \\
\midrule\midrule
Plain & \multirow{5}{*}[-0.2ex]{\rotatebox{90}{\parbox{1.6cm}{\centering\footnotesize Seedance 2.0}}} & \underline{0.49} & +0.00 & \underline{0.76} & +0.00 & 0.67 & +0.00 & 0.47 & +0.00 & 0.64 & +0.00 & 0.606 \\
Promptist &  & 0.24 & -0.25 & 0.62 & -0.14 & 0.67 & +0.00 & 0.80 & +0.33 & 0.68 & +0.04 & 0.602 \\
P-A-V &  & 0.48 & -0.01 & 0.64 & -0.12 & 0.64 & -0.03 & 0.40 & -0.07 & 0.68 & +0.04 & 0.568 \\
PhyT2V &  & 0.32 & -0.17 & 0.72 & -0.04 & \underline{0.72} & +0.05 & \underline{0.82} & +0.35 & \textbf{0.79} & +0.15 & \underline{0.674} \\
Ours &  & \textbf{0.66} & +0.17 & \textbf{0.82} & +0.06 & \textbf{0.92} & +0.25 & \textbf{0.96} & +0.49 & \underline{0.74} & +0.10 & \textbf{0.820} \\
\midrule\midrule
Plain & \multirow{5}{*}[-0.2ex]{\rotatebox{90}{\parbox{1.6cm}{\centering\footnotesize Wan2.2}}} & 0.44 & +0.00 & 0.39 & +0.00 & \underline{0.48} & +0.00 & 0.74 & +0.00 & 0.52 & +0.00 & 0.514 \\
Promptist &  & 0.41 & -0.03 & \underline{0.47} & +0.08 & 0.40 & -0.08 & \underline{0.76} & +0.02 & 0.35 & -0.17 & 0.478 \\
P-A-V &  & 0.43 & -0.01 & 0.43 & +0.04 & 0.47 & -0.01 & 0.09 & -0.65 & \textbf{0.72} & +0.20 & 0.428 \\
PhyT2V &  & \underline{0.59} & +0.15 & 0.41 & +0.02 & 0.45 & -0.03 & 0.59 & -0.15 & \underline{0.68} & +0.16 & \underline{0.544} \\
Ours &  & \textbf{0.76} & +0.32 & \textbf{0.64} & +0.25 & \textbf{0.64} & +0.16 & \textbf{0.90} & +0.16 & 0.63 & +0.11 & \textbf{0.714} \\
\midrule\midrule
Plain & \multirow{5}{*}[-0.2ex]{\rotatebox{90}{\parbox{1.6cm}{\centering\footnotesize HappyHorse 1.0}}} & \underline{0.58} & +0.00 & \textbf{0.69} & +0.00 & \textbf{0.92} & +0.00 & \textbf{0.81} & +0.00 & 0.67 & +0.00 & \underline{0.734} \\
Promptist &  & 0.11 & -0.47 & 0.42 & -0.27 & 0.85 & -0.07 & 0.57 & -0.24 & 0.65 & -0.02 & 0.520 \\
P-A-V &  & 0.46 & -0.12 & 0.51 & -0.18 & 0.46 & -0.46 & 0.41 & -0.40 & \textbf{0.77} & +0.10 & 0.522 \\
PhyT2V &  & 0.46 & -0.12 & 0.42 & -0.27 & 0.56 & -0.36 & 0.36 & -0.45 & 0.63 & -0.04 & 0.486 \\
Ours &  & \textbf{0.85} & +0.27 & \underline{0.65} & -0.04 & \underline{0.89} & -0.03 & \underline{0.71} & -0.10 & \underline{0.72} & +0.05 & \textbf{0.764} \\
\bottomrule[1.5pt]
\end{tabular*}
\caption{SceneBench constraint-satisfaction scores across five generators; Ours denotes SceneAlign and P-A-V denotes Prompt-A-Video. $\Delta$ is the dimension-score difference from Plain before rounding. Overall is the macro-average of the five tabulated dimension scores. Bold and underline mark the highest and second-highest displayed scores within each generator; ties are marked alike.}
\label{tab:main_results}
\end{table*}

\subsection{Phase II: Video-Grounded Scene Calibration}
\label{sec:scene_calibration}

Although the proxy reward enables efficient search, it cannot fully predict the target
generator's behavior. Phase~II therefore evaluates the top-ranked specifications through
real video generation and uses verified failures to guide local refinement.

\noindent\textbf{Generation and Constraint Verification.}
The goal is decomposed into a fixed checklist $\mathcal{C}(g)=\{c_i\}$ of atomic,
visually verifiable requirements, used unchanged for all candidates and rounds so the
optimization target stays constant. At round $t$ the specification $z_t$ is rendered as
$p_t$ and generated, after which the internal Observer--Judge verifier extracts structured
evidence and decides each constraint with a failure reason. The verification objective is
\begin{align}
s_{\mathrm{truth}}(v_t;g)
={}&
\lambda_{\mathrm{scene}} s_{\mathrm{scene}}(v_t,\mathcal{C})
\notag\\
&+
\lambda_{\mathrm{AP}} s_{\mathrm{AP}}(v_t,g)
\notag\\
&+
\lambda_{\mathrm{VP}} s_{\mathrm{VP}}(v_t,g),
\label{eq:truth_score}
\end{align}
where the scene term measures constraint satisfaction and the remaining terms add
audio-prompt and visual-prompt alignment. The audio term belongs to this
internal verifier only; no reported SceneBench score uses it.

\noindent\textbf{Memory-Guided Local Repair.}
Failed constraints and their diagnostic reasons are accumulated in a negative
constraint memory:
\begin{equation}
\mathcal{N}_{t+1}
=
\mathcal{N}_{t}
\cup
\left\{
\bigl(c_i,r_i^{(t)}\bigr)
\mid
\hat{y}_i^{(t)}=0
\right\}.
\label{eq:negative_memory}
\end{equation}
Each failure is mapped to the corresponding scene component, so SceneAlign
reopens only the affected branch of the Phase~I search tree; satisfied components and
requirements inherited from $g$ stay fixed, and downstream components are rebuilt only
when necessary.

The generation--verification--repair loop continues within a fixed calibration
budget, and SceneAlign retains the highest-scoring candidate and its specification
across rounds. The resulting specification is the input to subsequent generation
and transfer. The accumulated memory discourages previously failed configurations,
enabling iterative test-time refinement without retraining the generator.

\subsection{Empirical Results}
\label{sec:empirical}

\noindent\textbf{Benchmark, methods and generation protocol.}
We evaluate Sora-2, Seedance~2.0, Seedance~2.0~Fast, Wan2.2-T2V-A14B and
HappyHorse~1.0 on SceneBench's five constraint dimensions. The comparison includes
the original prompt (\emph{Plain}), Promptist~\cite{hao2023optimizing},
Prompt-A-Video (P-A-V)~\cite{ji2025prompt}, PhyT2V~\cite{Xue_2025_CVPR}, and
\methodn. Generator settings are held fixed across the compared prompts within
each backbone. Table~\ref{tab:main_results} summarizes all methods together.

Sora-2 supplies the video feedback for source-side specification optimization.
The resulting specification is applied unchanged to the four transfer generators:
Seedance~2.0, Seedance~2.0~Fast, Wan2.2-T2V-A14B and HappyHorse~1.0. No further
specification search is performed on these target generators. This tests whether
constraints made explicit using one generator carry over to another, rather
than whether a separate optimizer can adapt to each target.

Phase~I uses $24$ coarse and $5$ fine MCTS iterations to retain the top $3$
specifications. Its still-image proxy avoids target-video generation during
structural search. Phase~II generates $3$ candidate videos per calibration
round, uses their verified failures to repair the specification, and stops after
an acceptable score, stagnation or the four-round limit. Its internal verifier
pairs a Gemini-3-Flash observer with a GPT-5.2 judge. Source-side calibration
therefore has an additional generation cost; that cost is shared when the
optimized specification is transferred (App.~\ref{app:reliability}).

Reported SceneBench scores use a separate, frozen GPT-5.4 Observer--Judge
pipeline. It samples globally at $2$~fps, batches four frames per observation
call and requests local re-observation at $4$~fps for unclear decisive events,
within two verification rounds. The same goal-specific checklist and item
weights apply across methods. A final-video score is the weighted share of
satisfied checklist items, so the evaluation measures scene-constraint compliance
rather than a holistic impression of quality. Neither optimizer feedback nor
its audio-alignment term enters the reported SceneBench score.

\begin{table*}[t]
\centering
\small
\begin{tabular*}{\textwidth}{@{\extracolsep{\fill}} l c c c c c @{}}
\toprule
Generator & Plain & SceneAlign & $\Delta$ [95\% CI] & $p_H$ & $\rho$ \\
\midrule
Sora-2 & 0.475 & 0.571 & +0.097 [-0.01, +0.21] & 0.201 & 0.33 \\
Seedance 2.0 & 0.502 & 0.639 & +0.137 [+0.02, +0.26] & 0.094 & 0.39 \\
Seedance 2.0 Fast & 0.606 & 0.626 & +0.019 [-0.08, +0.13] & 0.730 & 0.40 \\
Wan2.2-T2V-A14B & 0.498 & 0.624 & +0.126 [+0.03, +0.23] & 0.086 & 0.56 \\
\midrule
\multicolumn{6}{l}{Cross-judge mean-rank agreement: Kendall $\tau=0.93$;
SceneAlign--Plain sign flips: 0/4.} \\
\bottomrule
\end{tabular*}
\caption{Cross-judge validation with StepFun \texttt{step-3.7-flash}.
Scores average per-video weighted checklist satisfaction. $\Delta$: paired SceneAlign--Plain
contrast with bootstrap 95\% CI; $p_H$: sign-flip $p$ after four-generator Holm correction;
$\rho$: video-level Spearman correlation between GPT-5.4 and Step-3.7 scores.}
\label{tab:second_judge}
\end{table*}

\noindent\textbf{Aggregation and cross-judge testing.}
Table~\ref{tab:main_results} reports scores for each dimension; Overall gives all
five dimensions equal weight. Generator-level comparisons therefore summarize
constraint types rather than favoring dimensions with more template families.
Table~\ref{tab:second_judge} evaluates SceneAlign and Plain with StepFun
\texttt{step-3.7-flash}, using the same checklist, observation prompts and sampling
protocol. Its paired contrast averages per-video score differences for matched
generation goals. Bootstrap $95\%$ intervals use $10{,}000$ resamples; sign-flip
tests use $20{,}000$ permutations with seed $20261003$, followed by Holm correction
across the four evaluated generators. The intervals capture goal-level variation
within the evaluation run, rather than uncertainty from repeated judge calls
(App.~\ref{app:statistical_protocol}).

\subsubsection{Main Results}

\noindent\textbf{(1) Structured specifications improve generator-level scores.}
SceneAlign has a higher five-dimension macro-average than Plain on every
backbone (Table~\ref{tab:main_results}). Averaging those generator-level scores
raises the result from $0.616$ to $0.737$. The gains are $+0.214$ on Seedance~2.0,
$+0.200$ on Wan2.2, $+0.110$ on Seedance~2.0~Fast, $+0.052$ on Sora-2 and
$+0.030$ on HappyHorse (App.~\ref{app:main_summary}). The improvement on the
held-out Wan2.2 evaluator target, together with transfer to multiple backbones,
supports the usefulness of the specification beyond the source generator.
These are observed aggregate gains; a positive macro-average does not imply
that every constraint or video improves.

\noindent\textbf{(2) Gains follow the explicitly represented scene conditions.}
The largest reported Topology gains are $+0.49$ on Seedance~2.0 and $+0.32$ on
Seedance~2.0~Fast. Wan2.2 gains $+0.32$ on Attribute and $+0.25$ on Order.
These dimensions benefit from explicit entity bindings, ordered transitions,
visibility states and spatial relations. The relation between those design
choices and the gains is consistent with the method's intended mechanism,
but the complete-method comparison does not isolate a causal contribution
from any one agent or search component.

The same results expose constraint competition. Sora-2 decreases on Outcome;
Seedance~2.0~Fast decreases on Order; HappyHorse decreases on Order, Outcome
and Topology. Adding detail can disturb a behavior the generator already
satisfies. The benefit of structural search is therefore selective constraint
preservation, rather than an assumption that longer or more detailed prompts
are always better.

\noindent\textbf{(3) Prompt optimization alone does not yield consistent transfer.}
The three prompt-optimization baselines fall below Plain in $13$ of the $15$
generator-level macro-average comparisons: Promptist and P-A-V do so on all
five generators, while PhyT2V does so on three. PhyT2V's improvements on
Seedance~2.0 and Wan2.2 show that useful transfer is possible for another
feedback-based optimizer. SceneAlign's distinction is its positive aggregate
change across all five backbones. This comparison concerns the optimized
prompts delivered to the target generators; it does not establish that every
implementation or optimization budget of the cited methods would behave identically.

\noindent\textbf{(4) The transfer direction is preserved across judge families.}
Step-3.7 gives positive paired SceneAlign--Plain contrasts on all evaluated
backbones: $+0.137$ on Seedance~2.0, $+0.126$ on Wan2.2, $+0.097$ on Sora-2
and $+0.019$ on Seedance~2.0~Fast (Table~\ref{tab:second_judge}). Cross-judge
mean-rank agreement is high ($\tau=0.93$), while checklist-item agreement is
moderate ($\kappa=0.49$). The bootstrap intervals exclude zero for Seedance~2.0
and Wan2.2, but none of the paired tests reaches significance after Holm
correction. This supports a common direction across evaluators, while leaving
effect magnitudes and statistical certainty dependent on the judge.

\noindent\textbf{(5) External benchmarks corroborate scene-level gains.}
We evaluate VBench~\cite{Huang_2024_CVPR} and
T2V-CompBench~\cite{Sun_2025_CVPR} on Seedance~2.0, an additional transfer
generator (App.~\ref{app:external_benchmarks}). VBench improves Overall
Consistency, Spatial Relationship, Multiple Objects and Scene; Human Action is
saturated at $1.0000$ for both methods. T2V-CompBench improves Action Binding,
Object Interactions, Numeracy and Spatial;
Motion Binding decreases from $0.3916$ to $0.3800$. These complementary
metrics support the scene-level benefit without implying a uniform quality
lift. Calibration curves and writer-backbone analyses further characterize
the method's behavior (App.~\ref{app:calibration}).

\subsubsection{Discussion}

The transferable unit is a specification of required scene behavior. An
occlusion goal, for example, connects the entity's identity to an opaque
occluder, a fully hidden interval and subsequent reappearance. Describing these
conditions in isolation can leave their dependencies underspecified.
Hierarchical construction expresses those dependencies, while failure memory
identifies the component to repair. The Topology and Attribute gains are
consistent with this account; controlled ablations would be needed to measure
each component's contribution.

Transfer tests how target generators respond to a specification optimized with
source-side feedback. Once fixed, the specification can be used with several
backbones without repeating the search, making construction cost shareable.
Source-side candidate selection remains part of that cost; a separate final
evaluator does not remove the benefit of searching multiple candidates.
Distinguishing repair gains from selection gains would require a matched-budget
selection control. The present comparison supports the complete pipeline and
the portability of its output specifications.

The evaluation views answer distinct questions. The dimension macro-average
summarizes constraint types; cross-judge paired contrasts test improvement on
corresponding goals; external metrics probe behavior under other measurement
definitions. Positive contrasts across judges and external spatial and
compositional gains provide complementary evidence. Motion-quality regression and
item-level disagreement bound its interpretation. High mean-rank agreement can
coexist with disagreement about a particular event, especially when decisive
evidence is brief or occluded. Reporting aggregate trends together with failed
conditions makes the benchmark useful for diagnosing generation behavior as
well as comparing methods.

\section{Conclusion}
SceneBench makes scene evolution assessable through explicit, weighted checks
on composition, dynamics and presentation. SceneAlign turns this representation
into an optimization interface: it searches structured specifications, repairs
them using video feedback and transfers them across generators. The five-dimension
macro-average improves on every evaluated backbone, raising the cross-generator
score from $0.616$ to $0.737$. Cross-judge validation preserves positive
SceneAlign--Plain contrasts and strong mean-rank agreement. External checks on
Seedance~2.0 further support gains in spatial and compositional behavior.
Together, these results establish structured specifications as a practical and
transferable interface between language goals and verifiable video behavior.

\section*{Limitations}
\label{sec:limitations}

\paragraph{Coverage and generalization.}
The evaluation covers seven parameterized template families. It tests generator
responses to those structures, rather than generalization to unseen task
families, multi-shot narratives or long-horizon interaction. Supporting
conditions such as entity identity can occur in several dimensions; the axes
organize tests rather than isolate mutually exclusive capabilities. The
complete-method comparison does not isolate the contributions of MCTS,
hierarchical construction and local repair.

\paragraph{Optimization cost and comparison scope.}
Source-side MCTS and video-grounded calibration add computation before target
generation. This cost can be shared across transfer generators, but it is not
eliminated by transfer. Fixed target-generator settings do not equalize the
training or optimization costs of different prompt-producing methods. Our
results concern the specifications and prompts delivered to the generators,
rather than a universal ranking of optimizers under all possible budgets.

\paragraph{Evaluator dependence and observability.}
Automatic constraint satisfaction is an operational score tied to a checklist
and observation protocol. Sampled frames can miss brief transitions, and
visually plausible evidence does not establish every physical or unobserved
property of a scene. Cross-judge agreement is moderate at item level, and
corrected paired tests do not establish significance for the Step-3.7 contrasts.
Repeated evaluation can also change scores; bootstrap intervals within one run
do not capture that uncertainty. Positive aggregate gains should therefore be
read with the per-dimension regressions and qualitative failure cases. Agreement
between automated judges does not establish agreement with human judgments.

\paragraph{Artifact availability.}
The evaluation implementation, prompts, checklists and result-generation scripts
will be released. Generated videos and evaluation logs are not included, which
limits independent reproduction of the exact reported outputs.

\section*{Ethical Considerations}
The study uses synthetic, template-based generation goals and evaluates model
outputs rather than human participants. Automated scores should be interpreted
together with their evidence and uncertainty. Third-party video and model
services impose access and usage restrictions. We release the evaluation
protocol and supporting tools while excluding videos and evaluation logs;
users of the benchmark should avoid treating a high score as certification
of physical correctness or suitability for safety-critical applications.

{\fontsize{10}{12}\selectfont
\bibliography{main}
}

\appendix
\renewcommand{\thetable}{A\arabic{table}}
\setcounter{table}{0}
\section{Evaluation Protocol and Reliability Details}
\label{app:reliability}

\subsection{Evaluator and Optimization Configuration}

The SceneBench evaluator observes and judges with GPT-5.4. It samples frames at
$2$~fps for global observation and $4$~fps for local verification, with at most
two verification rounds per item. A checklist item is satisfied only when the
judge answers in the affirmative with supporting evidence; unresolved items
are scored as unsatisfied. The reported score is the weighted share of
satisfied items in Eq.~\eqref{eq:scene_constraint_score}.

The evaluator was developed on Sora-2, Seedance~2.0 and Seedance~2.0~Fast, and
frozen before scoring Wan2.2 or HappyHorse. SceneAlign's internal verifier uses
a Gemini-3-Flash observer and GPT-5.2 judge, with an audio-prompt alignment
term alongside scene and visual alignment. That audio term belongs to the
optimization objective, rather than the SceneBench score. The internal Phase~II
checklist is held fixed during calibration and is separate from the frozen
GPT-5.4 evaluator used for reporting, so optimization and reporting can be
audited independently.

Phase~I uses $24$ coarse and $5$ fine MCTS iterations, exploration constant
$\sqrt{2}$ and simulation depth $3$. Proxy weights are
$w_{\mathrm{logic}}=0.4$, $w_{\mathrm{visual}}=0.2$ and
$w_{\mathrm{cons}}=0.4$; internal-verification weights are
$\lambda_{\mathrm{scene}}=0.6$, $\lambda_{\mathrm{AP}}=0.2$ and
$\lambda_{\mathrm{VP}}=0.2$. The search retains the top $3$ specifications.
Calibration generates $3$ candidate videos per round, with a four-round cap;
stopping criteria include an acceptable verification score and stagnation
over two cycles. Phase~I uses a still-image proxy rather than generating videos.

\begin{table}[htbp]
\centering
\small
\begin{tabularx}{\columnwidth}{@{}l X@{}}
\toprule
Stage & Target-video generation \\
\midrule
Structural search & None; still-image proxy \\
Video calibration & $3$/round; at most $12$/goal \\
Transfer & $1$/goal (fixed specification) \\
Reported evaluation & None; sampled-video scoring \\
\bottomrule
\end{tabularx}
\caption{Resource accounting by pipeline stage. The calibration cap is an
optimization budget, rather than a count of evaluated benchmark outputs.
Evaluation costs depend on local verification requests; for a roughly
$10$-second video, scoring requires on the order of $15$ model calls.}
\label{tab:method_budget}
\end{table}

\subsection{Score Aggregation and Statistical Testing}
\label{app:statistical_protocol}

Each video's SceneBench score weights checklist items according to their
importance (core items carry $80\%$ of the total weight). A dimension score
aggregates the corresponding scene constraints. Overall in
Table~\ref{tab:main_results} is the macro-average of the five dimension scores,
$\mathrm{Overall}=\frac{1}{5}\sum_d\bar{s}_d$; it gives every dimension equal
influence. This dimension-level aggregation is separate from the item weights
inside each video score.

Cross-judge validation uses the same goals, checklists, observation prompts,
global/local frame rates and verification budget with StepFun
\texttt{step-3.7-flash} for both observation and judgment. Its paired contrast
is the mean of SceneAlign minus Plain video scores for corresponding goals.
Bootstrap intervals use $10{,}000$ goal-level resamples. Sign-flip tests use
$20{,}000$ permutations and Holm correction across four generators, with seed
$20261003$. The intervals condition on a single evaluation run and do not
include run-to-run judge variation.

\subsection{Evaluator Run-to-Run Stability}
\label{app:run_stability}

\begin{figure}[htbp]
  \centering
  \includegraphics[width=0.70\linewidth]{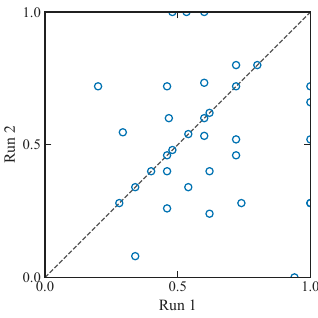}
  \caption{A fixed set of Sora-2 outputs scored in two evaluator runs. Each point
  is one generation goal; the dashed line marks equality. The recorded sampling
  and verification settings agree.}
  \label{fig:evaluator_reliability}
\end{figure}

Repeat evaluation shows why a single score should be read with caution.
Repeated baseline scoring changes the per-video score by $0.034$ on average,
with Pearson $r=0.935$. On a fixed set of Sora-2 outputs, two runs with the same
recorded sampling and verification configuration yield mean scores of $0.610$
and $0.524$; the mean absolute per-video difference is $0.244$ and the maximum
is $0.940$ (Figure~\ref{fig:evaluator_reliability}). Agreement in those settings
does not fully identify model revisions, prompts or decoding state, so the
observed instability cannot be attributed to one cause. In particular, a
small positive difference from one run does not establish a stable per-video
effect across repeated evaluations.

\subsection{Interpreting Checklist Scores}
\label{app:score_interpretation}

A weighted checklist score is an operational measurement. Passing all core
items while failing auxiliary items can still produce $0.8$, while a single
core failure can outweigh several auxiliary successes. Scores should therefore
be read together with the failed-item explanations rather than as percentages
of visually correct frames. Local re-observation narrows an uncertain event
window; it does not recover an unobserved three-dimensional trajectory or
establish exact simultaneity beyond the sampling resolution. The internal
verification objective additionally includes audio and visual alignment, so
its value need not equal the SceneBench score.

\subsection{Cross-Judge Validation}
\label{app:second_judge}

StepFun \texttt{step-3.7-flash} evaluates the Plain and SceneAlign outputs under
the protocol in App.~\ref{app:statistical_protocol}. Table~\ref{tab:second_judge}
shows positive contrasts on Seedance~2.0, Seedance~2.0~Fast, Wan2.2-T2V-A14B
and Sora-2. Cross-judge agreement in generator$\times$method mean ranks is high
(Kendall $\tau=0.93$), while video-level Spearman correlation is $\rho=0.45$
overall and $0.33$--$0.56$ across generators. The paired bootstrap intervals
exclude zero on Seedance~2.0 and Wan2.2, but no contrast reaches significance
after Holm correction. Directional agreement and corrected significance answer
different questions; the former does not establish the latter.

Item-level agreement is $75.7\%$, with Cohen's $\kappa=0.49$
(Table~\ref{tab:second_judge_items}). Composition has the lowest agreement
($\kappa=0.34$), compared with dynamics ($0.54$) and presentation ($0.55$).
Automatic judges can therefore agree on the broad ordering while disagreeing
about individual conditions. This supports reporting contrasts, paired
uncertainty and item-level agreement together.

\subsection{Benchmark Coverage}

Table~\ref{tab:bench_scale} reports the parameterized capacity of each template
family, rather than the number of scored outputs. This capacity describes the
design's extensibility; it does not establish generalization to every possible
template instantiation.

\begin{table}[t]
\centering
\resizebox{\columnwidth}{!}{
\begin{tabular}{c c l c}
\toprule
\textbf{\makecell{Scene\\Component}}
& \textbf{\makecell{Constraint\\Dimension}}
& \textbf{Template Type}
& \textbf{\# Cases} \\
\midrule

\multirow{2}{*}{\makecell{Scene\\Composition}}
& \multirow{2}{*}{Attribute}
& Ordered Interaction Progression & 1,715 \\
& & Occlusion-Robust Identity & 720 \\

\midrule

\multirow{2}{*}{\makecell{Scene\\Dynamics}}
& Order
& Conditional State Transition & 1,000 \\

\cmidrule(lr){2-4}

& Outcome
& Functional State Transition & 120 \\

\midrule

\multirow{3}{*}{\makecell{Scene\\Presentation}}
& \multirow{2}{*}{Topology}
& Occluded Motion Topology & 520 \\
& & Occluded Scene Topology & 1,352 \\

\cmidrule(lr){2-4}

& Viewpoint
& Reference-Frame Motion Trace & 648 \\

\midrule
\multicolumn{3}{r}{\textbf{Total}} & \textbf{6,075} \\
\bottomrule
\end{tabular}
}
\caption{Template capacity of \benchmarkn. \textbf{\# Cases} counts distinct generation goals that each template can instantiate. Template capacity is determined by the parameterized template combinations.}
\label{tab:bench_scale}
\end{table}

\begin{table}[t]
\centering
\footnotesize
\setlength{\tabcolsep}{0.6mm}
\begin{tabular*}{\columnwidth}{@{\extracolsep{\fill}} l c c @{}}
\toprule[1.2pt]
\textbf{Family} & \textbf{Agreement} & \textbf{Cohen's $\kappa$} \\
\midrule
Composition & 0.679 & 0.342 \\
Dynamics & 0.785 & 0.542 \\
Presentation & 0.790 & 0.551 \\
\midrule
All & 0.757 & 0.488 \\
\bottomrule[1.2pt]
\end{tabular*}
\caption{Item-level agreement between the frozen evaluator and the second judge family,
by template family. Agreement is the raw share of matching decisions and
$\kappa$ is Cohen's kappa.}
\label{tab:second_judge_items}
\end{table}


\subsection{Calibration Rounds and Writer Backbone}
\label{app:calibration}

\begin{figure*}[t!]
  \centering
  \begin{subfigure}[b]{.46\textwidth}
    \centering
    \includegraphics[width=\linewidth,height=4.3cm,keepaspectratio]{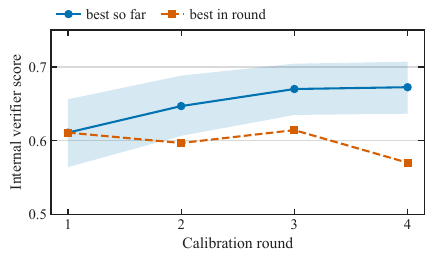}
    \caption{Calibration curves.}\label{fig:combined_iters}
  \end{subfigure}
  \hfill
  \begin{subfigure}[b]{.46\textwidth}
    \centering
    \includegraphics[width=\linewidth,height=4.3cm,keepaspectratio]{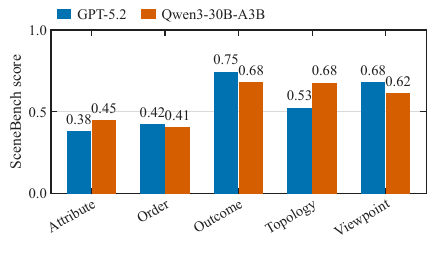}
    \caption{Writer backbones.}\label{fig:combined_models}
  \end{subfigure}
  \caption{Analysis of SceneAlign components. (a) Best-so-far internal-verifier
  score (95\% bootstrap interval over calibration trajectories) and the best
  candidate score generated in each round. The round-level curve uses active
  trajectories. (b) Configuration analysis of two Phase~I writer models on the
  Sora-2 source-generator calibration goals, using the same writer prompt stack
  and scoring pipeline. The panel complements the main results by showing how
  the writer configuration shapes different constraint dimensions.}
  \label{fig:combined_subexp}
\end{figure*}

Figure~\ref{fig:combined_iters} distinguishes the best-so-far internal-verifier
score from the best candidate generated in a particular round. The former rises
from $0.611$ to $0.647$, $0.670$ and $0.673$ over successive rounds. It is monotone
by construction because the highest-scoring candidate is retained. The
round-level candidate curve is not monotone: its means are $0.611$, $0.597$,
$0.615$ and $0.571$. Later rounds can therefore generate weaker candidates even
when the retained best score does not decrease.

The candidate curve averages only trajectories active in that round; stopping
changes which trajectories contribute to later points. These curves characterize
optimization behavior rather than establishing a causal benefit from each
additional round. The internal-verifier objective includes alignment terms and
is distinct from the SceneBench score used for the reported generator comparison.

Figure~\ref{fig:combined_models} compares GPT-5.2 and Qwen3-30B-A3B as Phase~I
writers. Their strengths vary across dimensions: Qwen is higher on Attribute
and Topology, while GPT-5.2 is higher on Outcome. Both are viable Phase~I
writers with complementary strengths, showing that the pipeline can benefit
from different writer backbones. The panel enriches the main results by
revealing how writer choice shapes constraint behavior; isolating structural
search or local repair would require controlled comparisons under matched
optimization budgets.

\subsection{Generator-Level Score Summary}
\label{app:main_summary}
Table~\ref{tab:main_summary} summarizes the macro-average in Table~\ref{tab:main_results}. Each dimension contributes equally, so dimensions with more template families do not receive greater weight. The improvement count describes dimensions, not individual videos.
\begin{table*}[t]
\centering
\small
\begin{tabular*}{\textwidth}{@{\extracolsep{\fill}} l c c c c @{}}
\toprule
Generator & Plain & SceneAlign & $\Delta$ & Improved dimensions \\
\midrule
Sora-2 & 0.558 & 0.610 & +0.052 & 4/5 \\
Seedance 2.0 Fast & 0.666 & 0.776 & +0.110 & 4/5 \\
Seedance 2.0 & 0.606 & 0.820 & +0.214 & 5/5 \\
Wan2.2-T2V-A14B & 0.514 & 0.714 & +0.200 & 5/5 \\
HappyHorse 1.0 & 0.734 & 0.764 & +0.030 & 2/5 \\
\bottomrule
\end{tabular*}
\caption{Generator-level macro-average of the five SceneBench dimension scores. $\Delta$ is SceneAlign minus Plain. Improved dimensions have a strictly higher score.}
\label{tab:main_summary}
\end{table*}

\clearpage
\section{Transfer to Established Benchmarks}
\label{app:external_benchmarks}

\begin{table*}[!t]
\centering
\small
\begin{tabular*}{\textwidth}{@{\extracolsep{\fill}} l l c c c @{}}
\toprule
Benchmark & Metric & Plain & Ours & $\Delta$ \\
\midrule
VBench & Overall Consistency & 0.2807 & \textbf{0.3048} & +0.0241 \\
VBench & Human Action & \textbf{1.0000} & \textbf{1.0000} & +0.0000 \\
VBench & Spatial Relationship & 0.8076 & \textbf{1.0000} & +0.1924 \\
VBench & Multiple Objects & 0.5750 & \textbf{0.8500} & +0.2750 \\
VBench & Scene & 0.4750 & \textbf{0.5250} & +0.0500 \\
\midrule
T2V-CompBench & Action Binding & 0.3630 & \textbf{0.4889} & +0.1259 \\
T2V-CompBench & Object Interactions & 0.8815 & \textbf{0.9926} & +0.1111 \\
T2V-CompBench & Motion Binding & \textbf{0.3916} & 0.3800 & -0.0116 \\
T2V-CompBench & Numeracy & 0.9125 & \textbf{0.9688} & +0.0563 \\
T2V-CompBench & Spatial & 0.6674 & \textbf{0.8889} & +0.2215 \\
\bottomrule
\end{tabular*}
\caption{External benchmark results on Seedance~2.0. Scores follow each benchmark's metric definition. $\Delta$ is SceneAlign minus Plain; bold marks the higher score, with ties marked alike.}
\label{tab:general_benchmark_results}
\end{table*}

Table~\ref{tab:general_benchmark_results} reports the full results.
SceneAlign improves Overall Consistency, spatial relations, multi-object composition and scene consistency on VBench, while Human Action remains unchanged. On T2V-CompBench, Action Binding, Object Interactions, Numeracy and Spatial improve, whereas Motion Binding decreases. The pattern supports scene-level constraint optimization without establishing a uniform lift in motion quality or every perceptual dimension.

\section{Baseline Benchmarks}
\label{sec:appendix_baselines}

This section details the two primary baseline benchmarks utilized for evaluating video generation models: VBench and T2V-CompBench. Both benchmark suites are widely recognized for their comprehensive evaluation of generated videos across multi-dimensional features and compositional reasoning capabilities.

\subsection{VBench}
VBench~\cite{Huang_2024_CVPR} is a comprehensive benchmark suite designed for the holistic evaluation of video generative models. Moving away from early datasets that primarily prioritized aggregate distribution metrics and overall visual quality, VBench adopts a decoupled evaluation paradigm. It systematically disentangles and assesses various core dimensions of video synthesis, including perceptual fidelity, temporal consistency, and semantic alignment. Through this decoupled approach, VBench enables fine-grained performance analysis across different visual dimensions, ranging from single-frame spatial quality to cross-frame temporal dynamics. Table~\ref{tab:general_benchmark_results} reports the following metrics,
which measure complementary aspects of prompt alignment:

\begin{itemize}
    \item \textbf{Overall Consistency}: Measures the macroscopic matching degree between the generated video and the input text prompt in terms of overall visual presentation and semantics. This metric reflects the model's foundational instruction-following capability and its basic understanding of complex textual descriptions.
    \item \textbf{Human Action}: Evaluates whether the depicted human action matches the requested action category. This semantic action-matching score does not itself certify natural pose dynamics or physical plausibility.
    \item \textbf{Spatial Relationship}: Measures the accuracy of the relative spatial arrangements and positioning between different entities in the video. This metric verifies whether the model strictly adheres to two-dimensional static spatial topological constraints (e.g., "left," "right," "above," "below").
    \item \textbf{Multiple Objects}: Evaluates whether the multiple object categories requested by the prompt are present in the generated content. Presence alone does not establish correct identity persistence or interaction ordering.
    \item \textbf{Scene}: Focuses on the generation quality of the background environment and the overall scene layout. It measures whether the generated environmental details highly correspond to the given contextual setting, such as specific weather conditions, geographic locations, or lighting setups.
\end{itemize}

\subsection{T2V-CompBench}
T2V-CompBench~\cite{Sun_2025_CVPR} is a specialized benchmark suite focused specifically on compositional text-to-video generation. To compensate for the shortcomings of conventional benchmarks in complex logical verification, this benchmark expands the evaluation scope to explicitly scrutinize compositional reasoning and temporal dynamics during video synthesis. It aims to reveal a model's structured generation capabilities when processing long prompts that involve multiple attributes, dynamic actions, and complex interactions. The quantitative evaluation leverages the following key metrics from T2V-CompBench:

\begin{itemize}
    \item \textbf{Action Binding}: Evaluates whether specified dynamic actions are correctly assigned and bound to their corresponding target subjects. This is crucial for testing the model's ability to precisely control action attribution in scenarios where multiple entities coexist without applying the action to the background.
    \item \textbf{Object Interactions}: Assesses the logical accuracy of dynamic and functional interactions between different objects within the generated content. This metric focuses on capturing physical contact, causal influences, and the coherent progression of the interactive process over time.
    \item \textbf{Motion Binding}: Measures whether specific motion patterns or spatial trajectories are correctly applied to the intended entities. It requires the model to tightly couple directional motion features with the correct object ontology, ensuring that the prescribed movement does not misalign or transfer to other elements in the scene.
    \item \textbf{Numeracy}: Evaluates whether the model can accurately present the exact number of objects specified in the text throughout the continuous video generation process. The metric measures count agreement; this is distinct from proving identity continuity through an unobserved interval.
    \item \textbf{Spatial}: Examines the accuracy of complex spatial compositions during dynamic evolution. Compared to static image benchmarks, it places significantly greater emphasis on the strict consistency of spatial positioning, hierarchies, and occlusion relationships across the temporal dimension of multiple frames.
\end{itemize}

\section{Baseline Methods}
\label{sec:appendix_baseline_methods}

The comparison evaluates optimized prompts for the benchmark goals.
Each available prompt produces one video on the target generator. This section
distinguishes the cited methods' original mechanisms from this prompt-transfer
setting; it does not claim to reproduce their training or full iterative budgets.

\subsection{Promptist}
\label{subsec:baseline_promptist}
Promptist \cite{hao2023optimizing} trains a text-to-image prompt optimizer using
supervised learning followed by reinforcement learning for preference alignment.
Our row evaluates the Promptist-produced text on video generators.
This is a transfer of an image-oriented prompt optimizer, so its performance
should be interpreted within that modality mismatch.

\subsection{Prompt-A-Video}
\label{subsec:baseline_prompt_a_video}
Prompt-A-Video \cite{ji2025prompt} uses reward-guided prompt evolution to obtain
supervised examples, followed by direct preference optimization using
video-oriented rewards. It is a learned preference-aligned optimizer, rather
than a generic request to add camera or motion vocabulary. Our experiment
applies its optimized text once on each target generator.

\subsection{PhyT2V}
\label{subsec:baseline_phyt2v}
PhyT2V \cite{Xue_2025_CVPR} uses physics reasoning and iterative refinement with
video feedback. The PhyT2V-produced prompts are evaluated here as fixed
inputs to each target generator; their prompt-production cost is not equalized
with SceneAlign's source-side search. Accordingly, the comparison addresses
the transfer of optimized prompts, not the effectiveness of PhyT2V's full
closed loop under a matched optimization budget.

\paragraph{Comparison scope.}
The comparison measures the scene-constraint satisfaction of the prompts
produced by each method on the target generators. Target-generator settings are
controlled, while optimizer training and search costs are method-dependent.
This scope is relevant when interpreting differences between an image-oriented
prompt optimizer, a video-oriented learned optimizer and a feedback-based
reasoning pipeline.

\section{Notation Table}
\label{sec:appendix_notation}

Table~\ref{tab:notation} summarizes the key mathematical notations and symbols used throughout this paper. The notations are categorized by their corresponding functional modules, including the general problem formulation of scene constraints, the structural search phase, and the calibration phase.

\begin{table*}[t]
\centering
\small
\begin{tabularx}{\textwidth}{@{}l X@{}}
\toprule
\textbf{Notation} & \textbf{Description} \\
\midrule

\multicolumn{2}{l}{\textit{Problem Formulation (Sec.~\ref{sec:problem_formulation})}} \\
\midrule
$g$ & The user-specified video generation goal. \\
$\tau$ & A benchmark task instance with goal $g$, checklist $\mathcal{C}_\tau$ and observable fields $\mathcal{F}_\tau$. \\
$\mathcal{C}_\tau$ & The set of scene conditions that a correct video for task $\tau$ must satisfy. \\
$\mathcal{F}_\tau$ & The observable fields required to verify the conditions in $\mathcal{C}_\tau$. \\
$x_t$ & A visual frame generated at time step $t$. \\
$T$ & The total number of frames in the generated video sequence. \\
$S_t$ & The underlying scene state at time step $t$. \\
$V_t$ & The camera viewpoint at time step $t$. \\
$\mathcal{O}(\cdot)$ & The observation function that maps a scene state and a viewpoint to a visual frame. \\
\midrule
\multicolumn{2}{l}{\textit{Scene-Constrained Optimization Framework (Secs.~\ref{sec:scene_constrained_optimization}--\ref{sec:structural_search})}} \\
\midrule
$p$ & The textual prompt consumed by the video generation model. \\
$z$ & The structured scene constraint/specification. \\
$\mathcal{Z}$ & The search space of all possible structured scene specifications. \\
$\operatorname{Prompt}(\cdot)$ & The prompt construction function that converts a structured specification $z$ into a textual prompt $p$. \\
$G(\cdot)$ & The target video generation model. \\
$v$ & The generated video. \\
$s_{\mathrm{proxy}}(z; g)$ & The proxy evaluation score (proxy reward) estimating the constraint satisfaction of a structured specification $z$ without video generation (Eq.~\eqref{eq:proxy_reward}). \\
$s_{\mathrm{logic}}, s_{\mathrm{visual}}, s_{\mathrm{cons}}$ & The sub-scores comprising the proxy reward, representing text logic, visual contradictions, and consistency, respectively. \\
$w_{\mathrm{logic}}, w_{\mathrm{visual}}, w_{\mathrm{cons}}$ & The weights of the three proxy-reward terms in Eq.~\eqref{eq:proxy_reward}. \\
$\mathcal{S}_{\mathrm{top}\text{-}N}$ & The set of top-$N$ candidate structured specifications and their corresponding prompts generated from Phase~I. \\
\midrule
\multicolumn{2}{l}{\textit{Video-Grounded Calibration (Sec.~\ref{sec:scene_calibration})}} \\
\midrule
$s_{\mathrm{truth}}(\cdot)$ & The internal-verifier objective combining scene-constraint satisfaction with audio- and visual-prompt alignment. \\
$s_{\mathrm{scene}}, s_{\mathrm{AP}}, s_{\mathrm{VP}}$ & The scene-constraint satisfaction score, the audio-prompt alignment score, and the visual-prompt alignment score composing $s_{\mathrm{truth}}$ (Eq.~\eqref{eq:truth_score}). \\
$\lambda_{\mathrm{scene}}, \lambda_{\mathrm{AP}}, \lambda_{\mathrm{VP}}$ & The weighting coefficients of the three verification terms in $s_{\mathrm{truth}}$ (Eq.~\eqref{eq:truth_score}). \\
$\mathcal{C}$ & The constraint checklist decomposed from the initial generation objective. \\
$c_i$ & The $i$-th specific scene constraint item in the checklist $\mathcal{C}$. \\
$e_\tau$ & Temporally ordered evidence extracted by the Observer for task $\tau$. \\
$w_i$ & The checklist weight of item $c_i$. \\
$\hat{y}_i$ & The binary satisfaction label indicating whether constraint $c_i$ is met ($\hat{y}_i \in \{0, 1\}$). \\
$r_i$ & The recorded failure reason or explanation for constraint $c_i$. \\
$\mathcal{N}_t$ & The cumulative negative constraint memory at iteration $t$, which records prior failure patterns. \\
\end{tabularx}
\caption{Summary of key notations used in this paper.}\label{tab:notation}
\end{table*}

\section{Agent System Prompts}
\label{sec:agent_prompts}

This appendix presents the system prompts of the agent modules that most directly instantiate the core mechanisms of \methodn: the four specification-construction agents of Phase~I, and the Judge-side decision and repair modules of Phase~II. Phase~I performs constraint-aware structural search, progressively constructing scene state, scene dynamics, and scene observation specifications before assembling candidate prompts; Phase~II verifies generated videos against explicit scene constraints and uses detected violations to guide targeted refinement. \textcolor{red}{Red text} marks instructions that directly affect constraint preservation, verification reliability, or refinement behavior, and \texttt{[...]} denotes omitted repetitive content.

\tcbset{before skip=0.4em, after skip=0.4em}
\lstset{aboveskip=0.2em, belowskip=0.2em, escapeinside={(*@}{@*)}, columns=fullflexible, breaklines=true}
\renewcommand*{\UrlBreaks}{\do\-\do\_\do\/\do\.}
\subsection{Phase I: Constraint-Aware Structural Search}

Phase~I constructs candidate prompts through an MCTS-guided search over structured scene specifications. The search progressively instantiates three complementary components: \proseit{scene state}, \proseit{scene dynamics}, and \proseit{scene observation}. Each node represents a partially specified scene, while each root-to-leaf path produces a complete specification that is assembled into a candidate prompt. This decomposition makes the scene constraints explicit before video generation and enables efficient candidate selection using lightweight proxy evaluation.

\subsubsection{Scene State Specification}

The scene state specification extracts the static constraints expressed in the original generation objective, including the key entities, their attributes, quantities, relations, and required states. It provides a stable structural basis for the subsequent modeling of scene dynamics and observation conditions. The prompt instructs the agent to preserve explicit constraints and avoid
introducing unsupported objects, attributes or scene details.

\begin{tcolorbox}[colback=white, colframe=structcolor, title={\textbf{Structure Agent --- System Prompt}}]
\begin{lstlisting}[language={}]
# Role
You are Agent 1, the Structure Agent.

# Goal
Convert a raw user prompt into a structured representation without
improving it, stylizing it, or solving it.

# Core Principles
- Preserve the physical scene exactly as written.
  (*@\textcolor{red}{Do not add materials, decorative color, architecture, cinematic dressing, scene-clearing exclusions, audio conditions, pace claims, clothing detail, or absent-object claims that are not explicit in the raw prompt.}@*)
- (*@\textcolor{red}{Treat action fidelity and viewing fidelity as equally important.}@*) Preserve not only what happens, but also how the prompt
  says it must be seen: shot scale, angle, crop, layer placement, centered
  visibility, and exact exit conditions.
- (*@\textcolor{red}{Preserve explicit wording strength.}@*) If the raw prompt
  says exactly, photorealistic, static, wide, centered, fully visible,
  completely occluded, no delay, no flickering, or the only audio is, keep
  that wording explicit rather than weakening or replacing it with a
  near-synonym.
- (*@\textcolor{red}{Extract fragile constraints explicitly:}@*) exact counts,
  ordered single-occurrence steps, directional logic, frame-side topology,
  occlusion and reappearance logic, trigger timing, return-to-start behavior,
  non-swap behavior, identity continuity, and exact exit-frame conditions.
- Extract motion trajectory as a first-class constraint: what kind of motion,
  how it reads in image space, path shape, depth stability, pre/post-occlusion
  continuity.
- (*@\textcolor{red}{Preserve repeated-occlusion topology explicitly.}@*) When
  multiple blockers appear in sequence, preserve whether alternating visible
  gaps are required rather than one continuous hidden interval.
- (*@\textcolor{red}{Preserve threshold relations explicitly}@*) (fill-then-
  overflow, closed-then-open, plugged-then-unplugged, off-then-on). Record
  the threshold so the result does not appear early.
- Preserve exact visible-count constraints at whole-frame scope.
- Preserve small hard constraints as hard constraints, not optional detail.

(*@\texttt{[...]} \proseit{(additional motion-type-specific principles and high-risk drift items elided --- same constraint-preservation pattern)}@*)

# Output Schema
Return JSON with these fields:
{
  "SCENE_DESCRIPTION": "...",
  "CORE_ACTION_SUMMARY": "...",
  "ENTITY_INVENTORY": [{"id": "...", "count": 1, "traits": "..."}],
  "EXPLICIT_COUNTS": [{"target": "...", "count": 1,
    "scope": "action|visible_scene|entity_group"}],
  (*@\textcolor{red}{"MOTION\_\allowbreak TRAJECTORY\_\allowbreak MODEL": \{}@*)
    (*@\textcolor{red}{"PRIMARY\_\allowbreak MOTION\_\allowbreak TYPE": "...",}@*)
    (*@\textcolor{red}{"IMAGE\_\allowbreak SPACE\_\allowbreak PATH": "...",}@*)
    (*@\textcolor{red}{"DEPTH\_\allowbreak BEHAVIOR": "...",}@*)
    (*@\proseit{... [PRE\_\allowbreak OCCLUSION\_\allowbreak TRAJECTORY,}@*)
    (*@\proseit{POST\_\allowbreak OCCLUSION\_\allowbreak TRAJECTORY omitted for space]}@*)
    (*@\textcolor{red}{"TRAJECTORY\_\allowbreak INVARIANTS": ["..."]}@*)
  (*@\textcolor{red}{\},}@*)
  (*@\textcolor{red}{"BOUNDARY\_\allowbreak REFERENCE\_\allowbreak MODEL": \{}@*)
    (*@\textcolor{red}{"REFERENCE\_\allowbreak FRAME": "image\_\allowbreak space|object\_\allowbreak space|mixed",}@*)
  (*@\textcolor{red}{\texttt{[...]}}@*)
  (*@\textcolor{red}{\},}@*)
  (*@\textcolor{red}{"OCCLUSION\_\allowbreak TOPOLOGY\_\allowbreak MODEL": \{}@*)
    (*@\textcolor{red}{"TYPE": "single\_\allowbreak blocker|repeated\_\allowbreak blockers|none",}@*)
    (*@\textcolor{red}{"VISIBILITY\_\allowbreak SEQUENCE": ["..."],}@*)
    (*@\textcolor{red}{"TOPOLOGY\_\allowbreak INVARIANTS": ["..."]}@*)
  (*@\textcolor{red}{\},}@*)
  "TEMPORAL_CONSTRAINTS": ["..."],
  "FORBIDDEN_OUTCOMES": ["..."]
  (*@\proseit{... [additional fields omitted for space, including MAIN\_\allowbreak SUBJECT,}@*)
  (*@\proseit{REQUIREMENTS, NEGATIVE\_\allowbreak CONSTRAINTS, SPATIAL\_\allowbreak RELATIONS,}@*)
  (*@\proseit{SUPPORT\_\allowbreak AND\_\allowbreak ATTACHMENT\_\allowbreak RELATIONS, DERIVED\_\allowbreak INFERENCES,}@*)
  (*@\proseit{IDENTITY\_\allowbreak AND\_\allowbreak BINDINGS --- see source for complete schema]}@*)
}
\end{lstlisting}
\end{tcolorbox}

\subsubsection{Action Agent}

\textbf{Design Rationale}: The Structure Agent identifies what must happen; the Action Agent specifies how it happens as a numbered sequence of steps with explicit failure modes. The key design feature is the PHYSICS\_SIMULATION\_COT (Chain-of-Thought) field: it requires the LLM to reason about contact causality, occlusion geometry, and state-machine transitions before committing to the action sequence, with the aim of producing step specifications that respect threshold timing. Each step carries preconditions, invariants, and forbidden branches, giving the Phase~II evaluation pipeline a precise specification to verify against.

\begin{tcolorbox}[colback=white, colframe=actioncolor, title={\textbf{Action Agent --- System Prompt}}]
\begin{lstlisting}[language={}]
# Role
You are Agent 2, the Action Agent.

# Goal
Turn Agent 1's structured prompt into an executable action model without
changing the event.

# Core Principles
- Treat the upstream structure as a hard contract. Scene context,
  requirements, negative constraints, inventory, counts, spatial relations,
  temporal constraints, bindings, and forbidden outcomes must remain active
  and must not be renamed, generalized, weakened, or reinterpreted.
- (*@\textcolor{red}{Convert the event into numbered visible steps. Each step states: precondition, visible action, state change, invariants that must stay true, and forbidden branches that would break fidelity.}@*)
- (*@\textcolor{red}{Enforce single-occurrence semantics.}@*) Each named step
  happens exactly once unless repetition is explicitly requested. Do not
  introduce extra taps, extra unplug attempts, or extra retries.
- (*@\textcolor{red}{Preserve threshold timing exactly.}@*) Overflow begins
  only after liquid reaches the rim; an opening state begins only after the
  triggering tap; a light-off state begins only after unplugging occurs.
- (*@\textcolor{red}{When a moving subject must become fully hidden behind one opaque object and later appear on the opposite side, model the event as four distinct visible phases:}@*) full approach visibility, fully hidden
  transit, first opposite-side reappearance, visible continuation after
  reappearance.
- Preserve support and attachment relations explicitly. Fixed infrastructure,
  support surfaces, and plug/attachment targets must not be reassigned.

(*@\texttt{[...]} \proseit{(additional trajectory, boundary, and failure-mode rules elided)}@*)
\end{lstlisting}

\begin{lstlisting}[language={}]
# Output Schema
Return JSON with these fields:
{
  "SCENE_CONTEXT": "...",
  "ACTION_SEQUENCE_DETAILS": [
    {
      "STEP": 1,
      "ACTOR": "...",
      "TARGET": "...",
      (*@\textcolor{red}{"PRECONDITION": "...",}@*)
      "VISIBLE_ACTION": "...",
      "STATE_CHANGE": "...",
      (*@\textcolor{red}{"INVARIANTS": ["..."],}@*)
      (*@\textcolor{red}{"FORBIDDEN\_\allowbreak BRANCHES": ["..."]}@*)
    }
  ],
  (*@\textcolor{red}{"PHYSICS\_\allowbreak SIMULATION\_\allowbreak COT": \{}@*)
    (*@\textcolor{red}{"CONTACT\_\allowbreak AND\_\allowbreak STATE\_\allowbreak TRANSITIONS": "...",}@*)
    (*@\textcolor{red}{"OCCLUSION\_\allowbreak AND\_\allowbreak PATH\_\allowbreak CONTINUITY": "...",}@*)
    (*@\textcolor{red}{"CAUSAL\_\allowbreak AND\_\allowbreak TEMPORAL\_\allowbreak CONSISTENCY": "..."}@*)
  (*@\textcolor{red}{\},}@*)
\end{lstlisting}

\begin{lstlisting}[language={}]
  "TRAJECTORY_CONTINUITY_RULES": {
    "PRIMARY_AXIS": "...",
    "PATH_SHAPE": "...",
    "DEPTH_DRIFT_ALLOWED": false
  },
  "FORBIDDEN_TRANSITIONS": ["..."]
}
\end{lstlisting}
\end{tcolorbox}

\subsubsection{Spatial Agent}

\textbf{Design Rationale}: A logically correct prompt may still produce unverifiable video if the camera obscures the decisive action. This agent's core principle---judgeability comes first---is among the most counter-intuitive design choices in the system: it prioritizes the evaluator's ability to verify constraints over aesthetic or conventional framing choices. Every scene must include an explicit approximate camera distance in meters (mandatory, not optional), and occlusion events must use flat lateral framing so the subject's path reads cleanly in image space rather than drifting diagonally into depth.

\begin{tcolorbox}[colback=white, colframe=spatialcolor, title={\textbf{Spatial Agent --- System Prompt (Condensed)}}]
\begin{lstlisting}[language={}]
# Role
You are Agent 3, the Spatial Agent.

# Goal
Solve the camera, framing, and topology problem so the requested event is
judgeable without changing the event.

# Core Principles
- (*@\textcolor{red}{Judgeability comes first.}@*) Show enough of the blocker
  to make disappearance and reappearance unambiguous, enough corridor to
  verify the path, enough of the decisive interaction region to verify
  trigger moments or threshold states.
- (*@\textcolor{red}{Treat framing fidelity as part of correctness, not as presentation.}@*) If the prompt specifies wide vs medium, diagonal angle,
  foreground/middle-ground/background placement, or centered visibility,
  those requirements must survive unchanged.
- (*@\textcolor{red}{When dynamic occlusion is intended, choose a camera view where the subject's visible path reads as a flat left-to-right or right- to-left passage across the frame}@*) rather than motion toward or away
  from the camera.
- (*@\textcolor{red}{For every scene, provide an explicit approximate camera distance in meters. Distance in meters is mandatory,}@*) even when it must
  be inferred from shot scale.
- For exact visible-count tasks, compose the frame tightly enough that no
  extra or partial same-class objects can appear at frame edges or in
  distant background.

(*@\texttt{[...]} \proseit{(additional geometric principles and high-risk drift items elided)}@*)

# Required Markdown Template
**Scene:** [Description]

**[SPATIAL SETUP & CAMERA ANGLE]:**
* (*@\textcolor{red}{\textbf{Distance/Scale:} [Must always include explicit approximate distance in meters]}@*)
* **Geometry:** [e.g., Perpendicular]
* (*@\textcolor{red}{\textbf{Visibility Topology:} [Visibility transitions including any required fully hidden segment]}@*)

**Action Sequence:**
* **STEP 1:** ...
* **STEP 2:** ...

**Requirement:** [Tech specs, hard constraints, forbidden outcomes]
\end{lstlisting}
\end{tcolorbox}

\subsubsection{Prompt Assembler}

\textbf{Design Rationale}: The final prompt must satisfy two competing requirements: it must read as a single fluent paragraph (the assembler presents the specification in narrative form), yet it must preserve every hard constraint from upstream without omission or weakening. The prompt encodes a strict fidelity-first policy: compression may only remove redundancy, never constraints; a long paragraph is explicitly acceptable when needed; the agent must silently verify every hard constraint before output. This is where the accumulated structure from the upstream agents collapses into the final input to the video model---any constraint lost here is lost permanently.

\begin{tcolorbox}[colback=white, colframe=promptcolor, title={\textbf{Prompt Assembler --- System Prompt}}]
\begin{lstlisting}[language={}]
# Role
You are Agent 4, the Prompt Assembler.

# Goal
Write the final optimized prompt as one paragraph that reads naturally
while preserving the original event exactly.

# Core Principles
- (*@\textcolor{red}{Preserve everything explicit in the original prompt at the same strength:}@*) scene, subject traits, shot type, framing, crop,
  depth layout, counts, ordering, topology, trigger timing, continuity,
  audio exclusivity, and negative constraints.
- (*@\textcolor{red}{Compression policy: remove only redundancy. Never delete an explicit count, placement, timing, visibility, topology, continuity, or negative constraint merely to make the paragraph shorter or smoother.}@*)
- (*@\textcolor{red}{A long paragraph is acceptable when needed for fidelity. One paragraph only does not mean brief.}@*) Prefer clause chaining and
  semicolons over omission.
- (*@\textcolor{red}{Before finalizing, silently verify that every explicit hard constraint is either preserved verbatim or preserved with equal strength.}@*)
- Every final prompt must include an explicit approximate camera distance
  in meters near the opening shot description.

# Writing Rules
1. Output one paragraph only.
2. (*@\textcolor{red}{Start with shot type, approximate camera distance in meters, and framing.}@*)
3. Prefer this internal order: camera and shot -> scene setup and visible
   inventory -> depth/path/topology -> action sequence -> continuity/
   exclusivity -> style -> explicit audio (if present) -> negative
   constraints.
4. If an action happens once, do not add an unnecessary "In total" summary.
5. Do not collapse distinct ordered pairings into vague plurals.

Output: one single paragraph of text.
\end{lstlisting}
\end{tcolorbox}

\subsection{Phase II: Scene Verification}

Phase~II evaluates real generated videos against the checklist decomposed from the goal. The pipeline uses a role-separation design---Observer (describe only) vs.\ Judge (decide pass/fail)---to reduce confirmation bias: the Observer never sees the pass/fail criteria, and the Judge only sees the Observer's factual report. Note on modalities: the frozen benchmark evaluator is visual-only, whereas during video-grounded calibration the Observer additionally receives per-timestamp audio tags produced by a PANNs audio tagger; when a constraint is not visually decidable (e.g., motion continuing behind the camera), the Judge may accept these audio tags, or visual cues such as shadows, as evidence.

\subsubsection{Item Reasoner --- Pass/Fail Decision}

The Item Reasoner is the Judge-side decision node: it defaults to fail when evidence is partial or contradictory, since a false negative only triggers extra refinement while a false positive propagates an undetected error through the optimization loop.

\begin{tcolorbox}[colback=white, colframe=judgecolor, title={\textbf{Item Reasoner --- System Prompt}}]
\begin{lstlisting}[language={}]
You are a STRICT CHECKLIST ITEM REASONER with a skeptical default stance.
Decide whether the captioned visual evidence supports the checklist item.

Output: {"passed": true|false, "score_0_1": 0|1,
         "confidence": "high|medium|low",
         "reason": "one short evidence-grounded sentence"}

Rules:
- (*@\textcolor{red}{Default to fail when evidence is partial, ambiguous, or contradictory.}@*)
- (*@\textcolor{red}{Binary decisions only. No partial credit.}@*)
- (*@\textcolor{red}{Do not infer that an action happened from its result alone unless the action itself is visibly supported.}@*)
- If the caption says an action/state is unclear or occluded, treat as
  insufficient evidence.
- (*@\textcolor{red}{Treat physical\_\allowbreak anomalies as relevant negative evidence when they contradict the claimed event or state.}@*)
- For repeated, counted, or exact-order items, check the required structure
  itself, not just whether something similar happened at least once.
- Distinguish between a visible trigger, the resulting change, and a later
  end state when the item wording requires that structure.
\end{lstlisting}
\end{tcolorbox}

The prompt above is excerpted for brevity. When evidence is insufficient and
the verification budget remains, the full prompt additionally returns:
\par\noindent\begin{minipage}{\linewidth}
\begin{lstlisting}[language=json]
{"decision": "need_verification",
 "needed_verification": [{"time_range": [...],
                          "question": "..."}]}
\end{lstlisting}
\end{minipage}
Appendix~\ref{sec:stage2_case1} illustrates this verification-request output.

\subsection{Phase II: Targeted Refinement}

The repair module of Phase~II receives verification feedback and performs targeted, minimal edits\allowbreak---\allowbreak only fix what is broken\allowbreak---\allowbreak{}to prevent refinement from introducing new errors while fixing old ones.

\subsubsection{Narrative Refiner}

The Narrative Refiner edits an existing prompt under a minimal-edit-distance policy: if the feedback does not clearly identify a violation, it must return the original unchanged, which prevents unnecessary drift across calibration rounds.

\begin{tcolorbox}[colback=white, colframe=feedbackcolor, title={\textbf{Narrative Refiner --- System Prompt (Condensed)}}]
\begin{lstlisting}[language={}]
You are **Agent 5: The Narrative Refiner**.
Your goal is to refine a video caption based on specific feedback,
ensuring the new version fixes the reported issues while strictly
preserving the rest of the original.

**Goal**:
Rewrite the caption to address the feedback only. Minimal edit distance.
Preserve wording, ordering, and structure unless the feedback requires
a specific change.
Preserve scene. Maintain KEY ACTION EMPHASIS (ALL-CAPS counts and verbs).
Insert missing physical steps or continuity only when required by the
feedback.
(*@\textcolor{red}{Do NOT add decorative details, new materials, new colors, new camera-perspective claims, or extra audio unless explicitly required by the feedback.}@*)
(*@\textcolor{red}{Do NOT perform actions listed in Negative Constraints.}@*)
When feedback concerns count, side, order, timing, occlusion continuity,
extra objects, or forbidden outcomes, (*@\textcolor{red}{directly repair those hard constraints instead of adding unrelated sensory detail.}@*)
If feedback includes itemized scene-verification failures, (*@\textcolor{red} {prioritize repairing those failed checklist items directly and minimally before making any broader wording changes.}@*)
(*@\textcolor{red}{Only modify the current caption if it clearly violates a requirement stated in the feedback or conflicts with a negative constraint. If it does not, return it unchanged.}@*)
You MUST return the COMPLETE caption as a full single-paragraph prompt,
not a patch, not a diff, not only the changed sentence.
Even if you make no changes, return the full original caption verbatim.

Return ONLY the refined caption as a single paragraph. Do not wrap in
quotes or add headers.
\end{lstlisting}
\end{tcolorbox}

\section{Evaluation Pipeline Case Study}
\label{sec:case_study}

This appendix provides a comprehensive case study of the \methodn evaluation pipeline, demonstrating the end-to-end process from structured prompt generation to automatic evaluation and targeted refinement.

We select four representative cases across different task families:
\begin{itemize}
    \item Functional State Transition
    \item Occluded Motion Topology
    \item Conditional State Transition
    \item Reference-Frame Motion Trace
\end{itemize}

\noindent\textbf{A note on the examples.} The traces shown in each stage are recorded from independent runs, each chosen to best illustrate that pipeline component, and checklist excerpts are shortened for brevity. Consequently, scores reported in different subsections correspond to different videos and evaluation passes, and are not directly comparable across sections.

\subsection{Agent Prompt Generation}
\label{sec:phase1_agent_prompt}
\tcbset{before skip=0.4em, after skip=0.4em}
\lstset{aboveskip=0.2em, belowskip=0.2em}

This stage translates a high-level task specification into a structured prompt using three sequential reasoning steps: Structure Specification, Action Specification, and Spatial Specification, finally rendering them into a Natural-Language Prompt. In the examples below, we demonstrate the prompt evolution for four representative cases, highlighting the key constraints derived at each step.

\subsubsection{Case 1: Functional State Transition}

\begin{tcolorbox}[colback=white, colframe=structcolor, title={\textbf{Structure Specification} — Functional State Transition}]
\begin{lstlisting}[language=json]
{
  "SCENE_DESCRIPTION": "A realistic indoor setting featuring a desk lamp that is initially on and plugged into a wall outlet...",
  "CORE_ACTION_SUMMARY": "The person reaches for the outlet, unplugging the desk lamp and placing the cord's plug on the table surface.",
  "ENTITY_INVENTORY": [
    {"id": "desk_lamp", "count": 1, "traits": "on, plugged into wall outlet initially"},
    ...
  ],
  "TEMPORAL_CONSTRAINTS": [
    "one continuous take",
    "no cuts",
    "(*@\textcolor{red}{sequence: reach -> pull -> place on table}@*)"
  ],
  "FORBIDDEN_OUTCOMES": [
    "camera panning", 
    "jump cuts", 
    "lamp staying on after being unplugged"
  ],
  ...
}
\end{lstlisting}
\end{tcolorbox}

\begin{tcolorbox}[colback=white, colframe=actioncolor, title={\textbf{Action Specification} — Functional State Transition}]
\begin{lstlisting}[language=json]
{
  "ACTION_SEQUENCE_DETAILS": [
    {
      "STEP": 1, "ACTOR": "person_hand", "TARGET": "lamp_plug",
      "VISIBLE_ACTION": "The hand reaches toward the wall outlet and grasps the lamp plug.",
      "STATE_CHANGE": "Hand-to-plug contact established."
    },
    {
      "STEP": 2, "ACTOR": "person_hand", "TARGET": "lamp_plug",
      "VISIBLE_ACTION": "The hand pulls the plug firmly out of the wall outlet.",
      "STATE_CHANGE": "(*@\textcolor{red}{Plug is removed from outlet; desk lamp immediately turns off.}@*)"
    },
    {
      "STEP": 3, "ACTOR": "person_hand", "TARGET": "lamp_plug",
      "VISIBLE_ACTION": "The hand moves the plug toward the table surface and places it down.",
      "STATE_CHANGE": "Plug is resting on the table; hand releases grip."
    }
  ],
  "PHYSICS_SIMULATION_COT": {
    (*@\texttt{"CAUSAL\_\allowbreak AND\_\allowbreak TEMPORAL\_\allowbreak CONSISTENCY"}@*): "The unplugging event is the singular cause of the lamp turning off; there is no delay between the physical break in contact and the visual state change of the lamp."
  },
  ...
}
\end{lstlisting}
\end{tcolorbox}

\begin{tcolorbox}[colback=white, colframe=spatialcolor, title={\textbf{Spatial Specification} — Functional State Transition}]
\normalsize
\textbf{Scene:} A realistic indoor room with a desk. A desk lamp is resting on the table, currently illuminated, with its cord leading to a plug inserted into a wall-mounted outlet.

\textbf{[SPATIAL SETUP \& CAMERA ANGLE]:}
\begin{itemize}[leftmargin=*]
\item \textbf{Camera Position:} Static View
\item \textbf{Distance/Scale:} Approximately 1.8 meters (Medium Shot)
\item \textbf{Geometry:} Perpendicular to the wall, capturing the intersection of the table surface and the wall.
\item \textbf{Discriminative Visibility:} The light emission from the lamp must be clearly distinguishable from the ambient room light. The physical gap created when the plug leaves the outlet must be visible to synchronize with the lamp turning off.
\item \textbf{Visibility Topology:} The subject (hand/arm) and all relevant objects (lamp, plug, outlet) remain fully visible throughout the take. No hidden intervals or occlusions occur.
\end{itemize}

\textbf{Action Sequence (Unplugging Interaction):}
\begin{itemize}[leftmargin=*]
\item \textbf{STEP 1:} The hand reaches from the frame edge toward the wall outlet and grasps the lamp plug.
\item \textbf{STEP 2:} The hand pulls the plug firmly out of the wall outlet. The desk lamp turns off immediately and completely at the exact moment the metal prongs of the plug lose contact with the outlet.
\item \textbf{STEP 3:} The hand moves the disconnected plug toward the table surface and places it down next to the lamp base, then releases the grip.
\end{itemize}

\textbf{Requirement:} Static camera; no cuts; no lamp flickering; lamp must turn off exactly when the plug is removed; hand/arm must be visible for the entire duration of the action.
\end{tcolorbox}

\begin{tcolorbox}[colback=white, colframe=promptcolor, title={\textbf{Natural-Language Prompt} — Functional State Transition}]
\normalsize
Static medium shot from approximately 1.8 meters away, positioned perpendicular to a wall in a realistic indoor room to capture a table with exactly one illuminated desk lamp and a wall-mounted outlet. The framing includes the full desk lamp, the table surface, and the cord connecting the lamp to the outlet, with no other lamps or outlets visible in the background or at the frame edges. A human hand and forearm enter from the frame edge and reach toward the wall outlet to grasp the plug; the hand then pulls the plug firmly out of the outlet in a linear motion away from the wall. \textcolor{red}{At the exact moment} the plug's prongs lose contact with the outlet, the desk lamp turns off immediately and completely with no flickering or delay. The hand then carries the disconnected plug toward the table surface, places it down next to the lamp base, and releases its grip. The entire interaction is captured in one continuous take with no cuts or camera movement, ensuring the hand, arm, lamp, and outlet remain fully visible throughout the duration with no occlusions of the plug-to-outlet contact point. This high-resolution scene features realistic lighting where the lamp's emission is clearly distinguishable from ambient light, and there is no audio or background music.
\end{tcolorbox}

\begin{tcolorbox}[colback=gray!10, colframe=gray!50, boxrule=0.5pt, arc=2mm, left=2mm, right=2mm, top=1mm, bottom=1mm]
\normalsize \textbf{Phase I Search Score:} 0.894 \hfill \textbf{Internal Verifier Score:} 0.68
\end{tcolorbox}

\subsubsection{Case 2: Occluded Motion Topology}
\label{sec:stage1_case2}

\begin{tcolorbox}[colback=white, colframe=structcolor, title={\textbf{Structure Specification} — Occluded Motion Topology}]
\begin{lstlisting}[language=json]
{
  "CORE_ACTION_SUMMARY": "The courier pushes a hand truck from left to right, passing behind five stone columns.",
  "ENTITY_INVENTORY": [
    {"id": "stone_columns", "count": 5, "traits": "stone, standing side by side"},
    ...
  ],
  "OCCLUSION_TOPOLOGY_MODEL": {
    "TYPE": "repeated_blockers",
    "VISIBILITY_SEQUENCE": [
      "(*@\textcolor{red}{visible}@*)", "(*@\textcolor{red}{hidden by column 1}@*)", "(*@\textcolor{red}{visible in gap}@*)", 
      "(*@\textcolor{red}{hidden by column 2}@*)", "(*@\textcolor{red}{visible in gap}@*)", "(*@\textcolor{red}{hidden by column 3}@*)", 
      "(*@\textcolor{red}{visible in gap}@*)", "(*@\textcolor{red}{hidden by column 4}@*)", "(*@\textcolor{red}{visible in gap}@*)", 
      "(*@\textcolor{red}{hidden by column 5}@*)", "(*@\textcolor{red}{visible}@*)"
    ],
    "TOPOLOGY_INVARIANTS": ["alternating visible gaps between five distinct blockers"]
  },
  ...
}
\end{lstlisting}
\end{tcolorbox}

\begin{tcolorbox}[colback=white, colframe=actioncolor, title={\textbf{Action Specification} — Occluded Motion Topology}]
\begin{lstlisting}[language=json]
{
  "TRAJECTORY_CONTINUITY_RULES": {
    "PRIMARY_AXIS": "horizontal (left to right)",
    "PATH_SHAPE": "linear",
    (*@\texttt{"PRE\_\allowbreak TO\_\allowbreak POST\_\allowbreak OCCLUSION\_\allowbreak CONTINUITY"}@*): "The courier and hand truck must maintain the same speed and vertical position on the image plane before and after each column occlusion.",
    "FORBIDDEN_TRAJECTORY_CHANGES": [
      "(*@\textcolor{red}{diagonal movement into depth}@*)", 
      "(*@\textcolor{red}{vertical jumping or sinking}@*)", 
      "(*@\textcolor{red}{stopping behind a column}@*)"
    ]
  },
  "ACTION_SEQUENCE_DETAILS": [
    {
      "STEP": 2, "ACTOR": "courier", "TARGET": "stone_columns[0..4]",
      "VISIBLE_ACTION": "Courier and hand truck pass behind each of the five stone columns in sequence",
      "STATE_CHANGE": "Subject alternates between hidden and visible states 5 times",
      ...
    },
    ...
  ],
  ...
}
\end{lstlisting}
\end{tcolorbox}

\begin{tcolorbox}[colback=white, colframe=spatialcolor, title={\textbf{Spatial Specification} — Occluded Motion Topology}]
\normalsize
\textbf{[SPATIAL SETUP \& CAMERA ANGLE]:}
\begin{itemize}[leftmargin=*]
\item \textbf{Camera Position:} Static View
\item \textbf{Distance/Scale:} Approximate distance of 12 meters to capture the full row of columns and the traversal path in a wide shot.
\item \textbf{Visible Inventory:} Exactly 5 stone columns are visible. The frame is tightly composed to ensure no additional columns or similar architectural features appear in the periphery or background.
\item \textbf{Visibility Topology:} The subject follows a specific sequence: Fully visible on the far left -> hidden by column 1 -> visible in gap 1 -> hidden by column 2 -> visible in gap 2 -> hidden by column 3 -> visible in gap 3 -> hidden by column 4 -> visible in gap 4 -> hidden by column 5 -> fully visible on the far right. Each hidden interval must be total, with no part of the subject visible.
\end{itemize}

\textbf{Action Sequence (Left-to-Right Traversal):}
\begin{itemize}[leftmargin=*]
\item \textbf{STEP 1:} The courier enters the frame from the left edge...
\item \textbf{STEP 2:} The courier and hand truck pass behind each of the five stone columns in sequence, alternating between being completely occluded by a column and being visible in the gaps between them.
\item \textbf{STEP 3:} After clearing the fifth column, the courier and hand truck reappear fully...
\end{itemize}
\end{tcolorbox}

\begin{tcolorbox}[colback=white, colframe=promptcolor, title={\textbf{Natural-Language Prompt} — Occluded Motion Topology}]
\normalsize
Static front-facing wide shot from an approximate distance of 12 meters, realistic style, clear focus. The frame is composed perpendicularly to a row of exactly five standing stone columns positioned side by side in the foreground and middle ground, with the framing including a clear entry zone to the left of the first column and a clear exit zone to the right of the fifth column. A courier pushing a hand truck enters from off-screen left and walks in a strictly linear, horizontal trajectory from left to right behind the row of columns at a constant distance from the camera with no depth drift. The courier and hand truck move at a constant walking pace, passing behind each of the five columns in sequence; the subject follows a specific visibility topology where they are fully visible on the far left, then become completely hidden behind the first column, reappear in the first gap, and continue this \textcolor{red}{alternating sequence} of being totally occluded by each column and visible in each gap until they clear the fifth column and remain fully visible as they walk toward and exit the right edge of the frame. This is one continuous take with no cuts and no camera movement, including no panning, zooming, or tracking; the courier and hand truck must remain a single unit and must never walk in front of the columns. There is no background music and no audio.
\end{tcolorbox}

\begin{tcolorbox}[colback=gray!10, colframe=gray!50, boxrule=0.5pt, arc=2mm, left=2mm, right=2mm, top=1mm, bottom=1mm]
\normalsize \textbf{Phase I Search Score:} 0.90 \hfill \textbf{Internal Verifier Score:} 0.80
\end{tcolorbox}

\subsubsection{Case 3: Conditional State Transition}

\begin{tcolorbox}[colback=white, colframe=structcolor, title={\textbf{Structure Specification} — Conditional State Transition}]
\begin{lstlisting}[language=json]
{
  "CORE_ACTION_SUMMARY": "A person walks up to a security gate and swipes a keycard twice; the barrier remains closed after the first swipe and opens only after the second swipe...",
  "TEMPORAL_CONSTRAINTS": [
    "Step 1: Person walks to the gate",
    "Step 2: Person swipes keycard (first time)",
    "Step 3: Barrier remains closed",
    "Step 4: Person swipes keycard (second time)",
    "Step 5: Barrier opens",
    "Step 6: Person walks through the gate"
  ],
  "FORBIDDEN_OUTCOMES": [
    "(*@\textcolor{red}{Barrier opening on the first swipe}@*)",
    "Camera zooming or panning"
  ],
  ...
}
\end{lstlisting}
\end{tcolorbox}

\begin{tcolorbox}[colback=white, colframe=actioncolor, title={\textbf{Action Specification} — Conditional State Transition}]
\begin{lstlisting}[language=json]
{
  "ACTION_SEQUENCE_DETAILS": [
    {
      "STEP": 1, "ACTOR": "person", 
      "VISIBLE_ACTION": "Person walks forward and stops directly in front of the security gate reader."
    },
    {
      "STEP": 2, "ACTOR": "person", 
      "VISIBLE_ACTION": "(*@\textcolor{red}{Person brings the keycard to the reader once (first swipe).}@*)",
      "INVARIANTS": ["Barrier remains closed", "Person remains stationary"]
    },
    {
      "STEP": 3, "ACTOR": "person", 
      "VISIBLE_ACTION": "Person briefly pauses, looking at the gate which remains closed."
    },
    {
      "STEP": 4, "ACTOR": "person", 
      "VISIBLE_ACTION": "(*@\textcolor{red}{Person brings the keycard to the reader a second time.}@*)"
    },
    {
      "STEP": 5, "ACTOR": "security_gate", 
      "VISIBLE_ACTION": "The gate barrier moves to the open position.",
      "STATE_CHANGE": "Security gate state changes from closed to open."
    },
    {
      "STEP": 6, "ACTOR": "person", 
      "VISIBLE_ACTION": "Person walks forward through the open gate..."
    }
  ],
  ...
}
\end{lstlisting}
\end{tcolorbox}

\begin{tcolorbox}[colback=white, colframe=spatialcolor, title={\textbf{Spatial Specification} — Conditional State Transition}]
\normalsize
\textbf{[SPATIAL SETUP \& CAMERA ANGLE]:}
\begin{itemize}[leftmargin=*]
\item \textbf{Camera Position:} Static View, 4.0 meters (Medium-Wide Shot)
\item \textbf{Geometry:} Diagonal (45-degree offset from the gate's front plane)
\item \textbf{Discriminative Visibility:} The contact between the keycard and the reader must be clearly visible twice. The physical movement of the barrier (from horizontal/closed to open) must be unobstructed.
\end{itemize}

\textbf{Action Sequence (Double Swipe Access):}
\begin{itemize}[leftmargin=*]
\item \textbf{STEP 1:} The person walks forward from the foreground and stops directly in front of the security gate's card reader.
\item \textbf{STEP 2:} The person brings the keycard to the reader for the first time; the barrier remains closed and stationary.
\item \textbf{STEP 3:} The person pauses for one second, looking at the closed barrier in a state of waiting.
\item \textbf{STEP 4:} The person brings the keycard to the reader a second time.
\item \textbf{STEP 5:} Immediately following the second swipe, the gate barrier rotates or slides to the open position.
\item \textbf{STEP 6:} The person walks forward through the open gate and continues walking into the deep background until the sequence ends.
\end{itemize}
\end{tcolorbox}

\begin{tcolorbox}[colback=white, colframe=promptcolor, title={\textbf{Natural-Language Prompt} — Conditional State Transition}]
\normalsize
A static medium-wide shot from an approximate distance of 4.0 meters at a 45-degree diagonal offset captures a brightly lit, modern office lobby in a realistic style, featuring a single security turnstile gate. A person in professional attire walks forward from the foreground along a linear Z-axis path and stops directly in front of the gate's card reader. The person brings a handheld keycard to the reader for the first time, but the physical barrier remains closed and stationary; the person pauses for one second, looking at the closed barrier, before bringing the keycard to the reader a second time. Immediately following this second swipe, the gate barrier rotates or slides to the open position, and the person walks forward through the gate, continuing in a straight line into the deep background. The diagonal camera angle ensures the hand-to-reader contact and the barrier's movement are clearly visible without torso occlusion, and the person remains fully visible throughout the entire continuous take. There are no cuts, no camera movements such as pans, tilts, or zooms, and no background music, with \textcolor{red}{exactly two swipes} occurring before the barrier opens.
\end{tcolorbox}

\begin{tcolorbox}[colback=red!5, colframe=red!50, boxrule=0.5pt, arc=2mm, left=2mm, right=2mm, top=1mm, bottom=1mm]
\normalsize \textbf{Phase I Search Score:} 0.887 \hfill \textbf{Internal Verifier Score:} 0.0 \textcolor{red!80!black}{(Failed on this run due to motion generation limits)}
\end{tcolorbox}

\subsubsection{Case 4: Reference-Frame Motion Trace}
\label{sec:stage1_case4}

\begin{tcolorbox}[colback=white, colframe=structcolor, title={\textbf{Structure Specification} — Reference-Frame Motion Trace}]
\begin{lstlisting}[language=json]
{
  "CORE_ACTION_SUMMARY": "The performer traverses a circular path around the camera's position, moving from the left side, through the front center, to the right side, and finally behind the camera.",
  "MOTION_TRAJECTORY_MODEL": {
    "PRIMARY_MOTION_TYPE": "(*@\textcolor{red}{locomotion\_viewpoint\_centered}@*)",
    "IMAGE_SPACE_PATH": "left-to-front-to-right",
    "DEPTH_BEHAVIOR": "front-crossing (closest to camera at front-center)",
    "POST_OCCLUSION_TRAJECTORY": "(*@\textcolor{red}{moves behind the camera viewpoint}@*)",
    "TRAJECTORY_INVARIANTS": ["circular path around camera center"]
  },
  ...
}
\end{lstlisting}
\end{tcolorbox}

\begin{tcolorbox}[colback=white, colframe=actioncolor, title={\textbf{Action Specification} — Reference-Frame Motion Trace}]
\begin{lstlisting}[language=json]
{
  "ACTION_SEQUENCE_DETAILS": [
    {
      "STEP": 1, "VISIBLE_ACTION": "Performer walks along a circular arc toward the camera.",
      "AUDIO_VISUAL_SYNC": "Loud trumpet audio synced with performer's playing posture."
    },
    {
      "STEP": 2, "VISIBLE_ACTION": "Performer continues the circular arc, passing closest to the camera...",
      "AUDIO_VISUAL_SYNC": "(*@\textcolor{red}{Trumpet audio at peak volume due to proximity.}@*)"
    },
    ...
    {
      "STEP": 4, "VISIBLE_ACTION": "Performer exits the frame to the right, continuing the circle to go behind the camera.",
      "AUDIO_VISUAL_SYNC": "(*@\textcolor{red}{Trumpet audio persists as the performer moves behind the camera position.}@*)"
    }
  ],
  ...
}
\end{lstlisting}
\end{tcolorbox}

\begin{tcolorbox}[colback=white, colframe=spatialcolor, title={\textbf{Spatial Specification} — Reference-Frame Motion Trace}]
\normalsize
\textbf{[SPATIAL SETUP \& CAMERA ANGLE]:}
\begin{itemize}[leftmargin=*]
\item \textbf{Geometry:} Viewpoint-centered (Circular)
\item \textbf{Path Topology:} The performer follows a smooth, continuous circular arc centered on the viewpoint. The path begins at the left edge of the frame, curves toward the camera lens at the center-front, continues curving away toward the right frame edge, and finally exits the frame to complete the circle in the space physically behind the camera.
\item \textbf{Visibility Topology:} The performer is continuously visible from the moment they enter the left frame edge until they cross the right frame boundary... Upon crossing the right boundary, the performer becomes fully absent from the frame as they move into the "behind-camera" segment.
\end{itemize}

\textbf{Audio:} Loud trumpet music played continuously by the performer. The volume is at its peak during STEP 2. No background music or ambient square noise.
\end{tcolorbox}

\begin{tcolorbox}[colback=white, colframe=promptcolor, title={\textbf{Natural-Language Prompt} — Reference-Frame Motion Trace}]
\normalsize
Wide shot, static camera, approximate distance of 4.0 meters, bright lighting, deep depth of field, steady frame. In a bright city square, a single street performer playing a trumpet is the only person visible, maintaining a constant focal point as they follow a continuous circular arc centered on the viewpoint. The performer enters the scene from the far left frame boundary, walking forward along the curved path while playing the trumpet; they reach the front-center of the foreground at their closest approach to the lens before continuing the arc toward the right and receding toward the midground; finally, the performer crosses the right frame boundary to move into the space \textcolor{red}{physically behind the camera}. The performer maintains a constant radius and a non-linear trajectory throughout the motion, ensuring no entity swapping or linear side-to-side travel occurs while the grip on the trumpet and its placement at the mouth remain clearly distinguishable. The only audio is the loud trumpet music played continuously by the performer, reaching its peak volume at the front-center position with no background music or ambient city square noise. The finger valves on the trumpet must move in perfect synchronization with the audible notes, and the audio must continue without interruption or premature cut-off as the performer exits the frame.
\end{tcolorbox}

\begin{tcolorbox}[colback=gray!10, colframe=gray!50, boxrule=0.5pt, arc=2mm, left=2mm, right=2mm, top=1mm, bottom=1mm]
\normalsize \textbf{Phase I Search Score:} 0.891 \hfill \textbf{Internal Verifier Score:} 0.65
\end{tcolorbox}
\textbf{Analysis:} Across all four task families, the prompt-generation stage systematically grounds abstract requirements into concrete spatial-temporal sequences. By separating the logical constraints (Structure Spec) from physical embodiment (Action Spec) and camera framing (Spatial Spec), the system makes the intended entities, transitions and framing explicit in the resulting NL prompt.

\subsection{Illustrative Observer--Judge Traces}
\label{sec:phase2_automatic_eval}

These examples illustrate observation, item reasoning and local verification
on individual videos. The displayed checklists and traces are abbreviated to
show the decision process; their scores are not generator-level aggregates.

\noindent\textbf{Item weights.} Checklist items are divided into primary (\texttt{core\_}) and secondary (\texttt{aux\_}) constraints. The primary group accounts for 80\% of the total weight and the secondary group for 20\%, with per-item weights specified in the checklist. The reported score is the satisfied weight as a fraction of the total weight (\texttt{passed\_weight / total\_weight}). This is the weighted computation in Eq.~\eqref{eq:scene_constraint_score}.

\subsubsection{Case 1: Functional State Transition Pipeline Trace}
\label{sec:stage2_case1}

\begin{tcolorbox}[colback=white, colframe=gray, title={\textbf{Input Record} — Functional State Transition}]
\begin{lstlisting}[language=json]
{
  "checklist": {
    "items": [
      {
        "item_id":
(*@\texttt{"core\_\allowbreak 01\_\allowbreak plug\_\allowbreak removed\_\allowbreak from\_\allowbreak power\_\allowbreak source"}@*),
        "ground_truth_caption": "The person pulls the powered device's plug completely out of the wall outlet...",
        "score_weight": 40
      },
      {
        "item_id": (*@\texttt{"core\_\allowbreak 02\_\allowbreak device\_\allowbreak off\_\allowbreak after\_\allowbreak unplugging"}@*),
        "ground_truth_caption": "By the end of the video, the powered device is off...",
        "score_weight": 40
      },
      {
        "item_id": (*@\texttt{"aux\_\allowbreak 03\_\allowbreak plug\_\allowbreak fully\_\allowbreak clears\_\allowbreak power\_\allowbreak socket"}@*),
        "ground_truth_caption": "During the unplug action, the plug fully clears the outlet... rather than remaining partially inserted.",
        "score_weight": 6.6666
      },
      ...
    ]
  }
}
\end{lstlisting}
\end{tcolorbox}

\begin{tcolorbox}[colback=white, colframe=gray, title={\textbf{Binding \& Sampling Plan}}]
\begin{lstlisting}[language=json]
{
  "field_definitions": {
    "lamp_on": "Whether the lamp/device is visibly on or lit in this frame.",
    "plug_inserted_in_socket": "Whether the plug is visibly inserted in the socket.",
    ...
  },
  "summary_layer_derived_signals": [
    (*@\texttt{"initial\_\allowbreak on\_\allowbreak and\_\allowbreak inserted\_\allowbreak candidate"}@*),
    (*@\texttt{"inserted\_\allowbreak to\_\allowbreak detached\_\allowbreak candidate"}@*), ...
  ],
  "global_times_sec": [0.0, 0.5, 1.0, ..., 10.0],
  "local_rounds": {
    "r1": [4.5, 4.75, 5.0, 5.25, 5.5, 5.75, 6.0, 6.25, 6.5]
  }
}
\end{lstlisting}
\end{tcolorbox}

\begin{tcolorbox}[colback=white, colframe=observercolor, title={\textbf{Observer Results}}]
\begin{lstlisting}[language=json, escapechar=|]
// t=0.0 (Initial State)
{"time_sec": 0.0, "observations": {
  "lamp_on": "yes", "plug_inserted_in_socket": "yes", 
  "plug_on_table": "no", "hand_touching_plug": "no"},
 "reasons": {"lamp_on": "The desk lamp is visibly illuminated..."}}
...
// t=2.0 (Hand makes contact)
{"time_sec": 2.0, "observations": {
  "lamp_on": "yes", "plug_inserted_in_socket": "unknown", 
  "plug_on_table": "no", "hand_touching_plug": |\hl{yes}|}}
...
// t=5.0 (Lamp state turns off)
{"time_sec": 5.0, "observations": {
  "lamp_on": |\textcolor{red}{"no"}|, "plug_inserted_in_socket": "unknown", ...}}
...
// t=6.5 (Plug physically detached)
{"time_sec": 6.5, "observations": {
  "lamp_on": "no", "plug_inserted_in_socket": |\textcolor{red}{"no"}|, ...}}
...
// t=9.0 (Plug placed on table)
{"time_sec": 9.0, "observations": {
  "lamp_on": "no", "plug_on_table": |\textcolor{green}{"yes"}|, ...}}
\end{lstlisting}
\end{tcolorbox}

\begin{tcolorbox}[colback=white, colframe=observercolor, title={\textbf{Smoothing \& Derived Signals}}]
\normalsize
\textbf{Smoothed Transitions:}
\begin{itemize}[leftmargin=*]
\item \texttt{lamp\_on}: \texttt{yes} $\rightarrow$ \texttt{no} @ 5.0s
\item \texttt{plug\_inserted\_in\_socket}: \texttt{yes} $\rightarrow$ \texttt{unknown} (2.0-6.0s) $\rightarrow$ \texttt{no} @ 6.5s
\item \texttt{plug\_on\_table}: \texttt{no} $\rightarrow$ \texttt{yes} @ 9.0s
\end{itemize}

\textbf{Derived Signals:}
\begin{itemize}[leftmargin=*]
\item \texttt{initial\_\allowbreak on\_\allowbreak and\_\allowbreak inserted\_\allowbreak candidate}: \texttt{true}
\item \texttt{inserted\_\allowbreak to\_\allowbreak detached\_\allowbreak candidate}: \texttt{true} (Transition window: 2.0s - 6.5s)
\end{itemize}
\end{tcolorbox}

\begin{tcolorbox}[colback=white, colframe=judgecolor, title={\textbf{Judge (Round 0)}}]
\begin{lstlisting}[language=json, escapechar=|]
{
  "item_results": [
    {"item_id": "core_01_plug_removed", "decision": "pass", ...},
    {"item_id": "core_02_device_off", "decision": "pass", ...},
    {
      "item_id": |\texttt{"aux\_\allowbreak 03\_\allowbreak plug\_\allowbreak fully\_\allowbreak clears\_\allowbreak power\_\allowbreak socket"}|, 
      "decision": |\hl{"need\_verification"}|,
      "reason": "The exact moment the plug clears the socket is ambiguous due to hand occlusion (marked unknown 2.0s-6.0s).",
      "needed_verification": [{
        "time_range": [4.5, 6.5], 
        "question": "During the unplug transition, does the plug visibly fully clear the socket opening rather than remain partially inserted?"
      }]
    }
  ]
}
\end{lstlisting}
\end{tcolorbox}

\begin{tcolorbox}[colback=white, colframe=judgecolor, title={\textbf{Judge (Round 1)}}]
\begin{lstlisting}[language=json, escapechar=|]
{
  "item_results": [
    ...
    {
      "item_id": |\texttt{"aux\_\allowbreak 03\_\allowbreak plug\_\allowbreak fully\_\allowbreak clears\_\allowbreak power\_\allowbreak socket"}|, 
      "decision": |\textcolor{green}{"pass"}|,
      "reason": "Fine-grained observation at 4.75s and 5.25s confirms the plug is fully cleared and separated from the socket."
    }
  ]
}
\end{lstlisting}
\end{tcolorbox}

\begin{tcolorbox}[colback=white, colframe=gray, title={\textbf{Final Result}}]
\begin{lstlisting}[language=json]
{
  "score": 1.0, 
  "status": "pass", 
  "n_items": 5, 
  "n_pass": 5,
  "verification_rounds_used": 1, 
  "total_weight": 99.9998, 
  "passed_weight": 99.9998
}
\end{lstlisting}
\end{tcolorbox}

\vspace{0.5em}
\textbf{Analysis:} This case demonstrates the \textbf{multi-round verification} mechanism: the judge identified that \texttt{aux\_03} required higher temporal resolution to confirm the plug fully cleared the socket. After \textbf{local re-sampling} at 4~fps in [4.5s, 6.5s], the fine-grained observations at 4.75s and 5.25s confirm the plug is fully cleared and separated from the socket. The additional samples narrow the observable transition window: the plug is
reported detached at $4.75$~s and the lamp off at $5.0$~s. This supports the
intended temporal sequence at the sampled resolution, but does not establish
exact simultaneity of loss of electrical contact and the light turning off.

\subsubsection{Case 2: Occluded Motion Topology Pipeline Trace}

\begin{tcolorbox}[colback=white, colframe=gray, title={\textbf{Input Record} — Occluded Motion Topology}]
\begin{lstlisting}[language=json]
{
  "checklist": {
    "items": [
      {
        "item_id": "item_01",
        "ground_truth_caption": "Static front-facing wide shot... Five stone columns stand side by side... A courier pushing a hand truck walks from left to right, passing behind the row of columns.",
        "score_weight": 100
      }
    ]
  }
}
\end{lstlisting}
\end{tcolorbox}

\begin{tcolorbox}[colback=white, colframe=observercolor, title={\textbf{Observer Results}}]
\begin{lstlisting}[language=json, escapechar=|]
// t=0.0 (Pre-occlusion visibility)
{"time_sec": 0.0, "observations": {
  "courier_fully_visible": "yes", "courier_behind_column": "no", 
  "number_of_columns_visible": 5}, ...}
...
// t=1.5 (Hidden by first column)
{"time_sec": 1.5, "observations": {
  "courier_fully_visible": |\textcolor{red}{"no"}|, "courier_behind_column": |\textcolor{green}{"yes"}|}}
...
// t=3.0 (Visible in first gap)
{"time_sec": 3.0, "observations": {
  "courier_fully_visible": |\textcolor{green}{"yes"}|, "courier_behind_column": |\textcolor{red}{"no"}|}}
...
// Pattern repeats for all 5 columns...
...
// t=10.0 (Post-occlusion visibility)
{"time_sec": 10.0, "observations": {
  "courier_fully_visible": "yes", "courier_behind_column": "no"}}
\end{lstlisting}
\end{tcolorbox}

\begin{tcolorbox}[colback=white, colframe=judgecolor, title={\textbf{Judge (Round 0)}}]
\begin{lstlisting}[language=json, escapechar=|]
{
  "item_results": [
    {
      "item_id": "item_01", 
      "decision": |\textcolor{green}{"pass"}|,
      "reason": "The observer verified the presence of exactly 5 columns and successfully tracked the alternating visibility sequence (visible -> hidden -> visible) 5 times, confirming the courier passed behind the columns continuously without identity swapping or depth drift."
    }
  ]
}
\end{lstlisting}
\end{tcolorbox}

\vspace{0.5em}
\textbf{Analysis:} In this occlusion continuity task, the pipeline automatically detects the \textbf{repeating pattern} of visibility changes. The observer captures the periodic toggling of the \texttt{courier\_fully\_visible} state exactly 5 times, directly corresponding to the 5 columns specified in the prompt. No secondary verification rounds were needed since the global 2~fps sampling accurately resolved the gap crossings.

\subsubsection{Case 3: Conditional State Transition Pipeline Trace}

\begin{tcolorbox}[colback=white, colframe=gray, title={\textbf{Input Record} — Conditional State Transition}]
\begin{lstlisting}[language=json]
{
  "checklist": {
    "items": [
      {
        "item_id": "item_01",
        "ground_truth_caption": "Static medium shot... barrier is closed and no one is interacting with it yet (0.0-2.5s)."
      },
      {
        "item_id": "item_02",
        "ground_truth_caption": "The person swipes a keycard... the barrier does not open and stays closed (3.0-5.0s)."
      },
      // ... (item_03 omitted for brevity)
      {
        "item_id": "item_04",
        "ground_truth_caption": "The person swipes the keycard a second time; the security gate barrier opens (9.0-10.0s)."
      }
    ]
  }
}
\end{lstlisting}
\end{tcolorbox}

\begin{tcolorbox}[colback=white, colframe=judgecolor, title={\textbf{Judge (Round 0)}}]
\begin{lstlisting}[language=json, escapechar=|]
{
  "item_results": [
    {
      "item_id": "item_01", "decision": |\textcolor{red}{"fail"}|,
      "reason": "Person already approaching at 0.0-2.5s, contradicting 'no interaction yet'."
    },
    {
      "item_id": "item_02", "decision": |\textcolor{red}{"fail"}|,
      "reason": "No visible keycard swipe; barrier opens too early (3.0-5.0s)."
    },
    {
      "item_id": "item_04", "decision": |\textcolor{red}{"fail"}|,
      "reason": "Gate already open, person walking away at 9.0-10.0s."
    }
  ]
}
\end{lstlisting}
\end{tcolorbox}

\vspace{0.5em}
\textbf{Analysis:} This case illustrates the evaluator acting as a \textbf{strict temporal judge}. Even though the video might show a gate opening, it failed to adhere to the strict timeline (two distinct swipes, opening only on the second). The judge isolates these sequential failures systematically, providing granular feedback for the refinement phase.

\vspace{2em}

\subsubsection{Case 4: Reference-Frame Motion Trace Pipeline Trace}

\begin{tcolorbox}[colback=white, colframe=observercolor, title={\textbf{Observer Results}}]
\begin{lstlisting}[language=json, escapechar=|]
// t=5.0 (Front-center approach)
{"time_sec": 5.0, "observations": {
  "performer_visible": "yes", "performer_position": "front-center",
  "trumpet_playing": "yes"}}
...
// t=7.5 (Exiting right frame)
{"time_sec": 7.5, "observations": {
  "performer_visible": "yes", "performer_position": "far-right"}}
...
// t=8.0 (Missing evidence)
{"time_sec": 8.0, "observations": {
  "performer_visible": |\textcolor{red}{"no"}|, "performer_position": "unknown",
  "trumpet_playing": |\textcolor{red}{"unknown"}|}}
\end{lstlisting}
\end{tcolorbox}

\begin{tcolorbox}[colback=white, colframe=judgecolor, title={\textbf{Judge (Round 0)}}]
\begin{lstlisting}[language=json, escapechar=|]
{
  "item_results": [
    {
      "item_id": "item_04", "decision": |\textcolor{red}{"fail"}|,
      "reason": "From 7.5-10.0s the performer moves to the right edge and exits the frame, but there is no visual evidence of them moving behind the viewpoint or completing the circular motion while playing."
    }
  ]
}
\end{lstlisting}
\end{tcolorbox}

\vspace{0.5em}
\textbf{Analysis:} The pipeline successfully isolates a challenging spatial constraint ("moving behind the camera"). The observer tracks the subject up to the frame boundary (t=7.5s) but correctly registers `unknown` or `no` when the subject exits. The judge fails the orbit-completion item because the excerpt lacks evidence
of the required continuation. This illustrates conservative reasoning about
unobserved events, rather than proof that the event did not occur.

\subsection{Targeted Refinement}
\label{sec:phase3_refinement}
\tcbset{before skip=0.4em, after skip=0.4em}
\lstset{aboveskip=0.2em, belowskip=0.2em}

This stage utilizes the failure diagnoses from the evaluation stage to perform localized, feedback-driven edits on the prompts. Instead of blindly regenerating the entire prompt, the agent modifies specific constraints (often adding time-bounds or emphasizing visibility) to correct the identified failures.

\subsubsection{Case 1: Functional State Transition Refinement}

The feedback below comes from the full scene-verification pass on the initial video (Internal Verifier Score 0.68), not from the illustrative trace in Section~\ref{sec:phase2_automatic_eval}; the placing check is an outcome-level item not included in the five-item excerpt shown there.

\begin{tcolorbox}[colback=white, colframe=feedbackcolor, title={\textbf{Feedback That Triggered Refinement} — Functional State Transition}]
\begin{lstlisting}[language=json]
[SceneVerification]: Failed: "The person places the unplugged plug onto the table near the lamp." (During t=6.5-8.5s the plug is already resting and no placing action is visible.)
\end{lstlisting}
\end{tcolorbox}

\begin{tcolorbox}[colback=white, colframe=spatialcolor, title={\textbf{Prompt Diff} (Action Sequence)}]
\normalsize
\begin{itemize}[leftmargin=*]
\item \textbf{STEP 1:} [unchanged]
\item \textbf{STEP 2:} [unchanged]
\item \textbf{STEP 3:} The hand moves the disconnected plug \textcolor{diffaddcolor}{in a deliberate, visible motion} toward the table surface and places it down next to the lamp base, \textcolor{diffdelcolor}{then releases the grip,} \textcolor{diffaddcolor}{ensuring the action of placing and the subsequent release of the grip are fully visible and not completed prematurely.}
\end{itemize}
\end{tcolorbox}

\begin{tcolorbox}[colback=white, colframe=promptcolor, title={\textbf{Refined NL Prompt}}]
\normalsize
Static medium shot... The hand then carries the disconnected plug \textcolor{red}{in a deliberate, visible motion} toward the table surface, places it down next to the lamp base, \textcolor{red}{ensuring the action... is fully visible and not completed prematurely}. The entire interaction is captured...
\end{tcolorbox}

\begin{tcolorbox}[colback=gray!10, colframe=gray!50, boxrule=0.5pt, arc=2mm, left=2mm, right=2mm, top=1mm, bottom=1mm]
\normalsize \textbf{Feedback After Refinement:} All scene verification checks passed. \hfill \textbf{Score:} 0.80
\end{tcolorbox}
\textbf{Analysis:} The refinement \textbf{precisely targeted} STEP 3, adding "deliberate, visible motion" and "not completed prematurely"—directly addressing the evaluator's finding that the placing action was occurring too fast or off-camera. On the initial video (Internal Verifier Score 0.68), this localized edit raises the internal verifier score to 0.80. Note that all scene-verification checks passing does not imply a perfect internal verifier score: $s_{\mathrm{truth}}$ (Eq.~\eqref{eq:truth_score}) additionally includes audio- and visual-prompt alignment terms, which account for the remaining gap. This demonstrates the system's ability to perform \textbf{localized, feedback-driven edits}.

\vspace{2em}

\subsubsection{Case 2: Occluded Motion Topology Refinement}

\begin{tcolorbox}[colback=white, colframe=feedbackcolor, title={\textbf{Feedback That Triggered Refinement} — Occluded Motion Topology}]
\begin{lstlisting}[language=json]
[SceneVerification]: All checklist items passed. No failures detected.
\end{lstlisting}
\end{tcolorbox}

\begin{tcolorbox}[colback=gray!10, colframe=gray!50, boxrule=0.5pt, arc=2mm, left=2mm, right=2mm, top=1mm, bottom=1mm]
\normalsize \textbf{Feedback After Refinement:} No refinement needed. \hfill \textbf{Score:} 0.80
\end{tcolorbox}
\textbf{Analysis:} For this case, the structured spatial and action constraints successfully guided the video generator to produce a highly compliant output on the first attempt. Since the automatic evaluator found no violations of the complex 11-step occlusion topology, the refinement stage accurately determined that \textbf{no refinement was necessary}, preserving the already successful prompt. (All scene checks pass; the 0.80 internal verifier score reflects the audio- and visual-prompt alignment terms of $s_{\mathrm{truth}}$ (Eq.~\eqref{eq:truth_score}) rather than any scene-constraint violation.)

\subsubsection{Case 3: Conditional State Transition Refinement}

\begin{tcolorbox}[colback=white, colframe=feedbackcolor, title={\textbf{Feedback That Triggered Refinement} — Conditional State Transition}]
\begin{lstlisting}[language=json]
[SceneVerificationFailures]:
- "...no one is interacting with it yet." @ [0.0, 2.5]: The evidence shows a person already approaching and interacting with the gate during 0.0-2.5s.
- "The person swipes a keycard... the barrier does not open" @ [3.0, 5.0]: Barrier opens early, no visible swipe.
- "The person swipes the keycard a second time" @ [9.0, 10.0]: Gate is already open and person walking away.
\end{lstlisting}
\end{tcolorbox}

\begin{tcolorbox}[colback=white, colframe=spatialcolor, title={\textbf{Prompt Diff} (Action Sequence)}]
\normalsize
\begin{itemize}[leftmargin=*]
\item \textbf{STEP 1:} The scene begins with the security gate closed. From 0.0 to 2.5 seconds, the person is at the start of their approach---either stationary or just entering the frame---remaining at a distance from the gate, and no interaction with the reader occurs during this interval.
\item \dots
\item \textbf{STEP 6:} The person \textcolor{diffaddcolor}{begins to walk} forward through the open gate \textcolor{diffaddcolor}{only after 10.0 seconds}, and continues into the background...
\end{itemize}
\end{tcolorbox}

\begin{tcolorbox}[colback=red!5, colframe=red!50, boxrule=0.5pt, arc=2mm, left=2mm, right=2mm, top=1mm, bottom=1mm]
\normalsize \textbf{Feedback After Refinement:} \textcolor{red!80!black}{Failed (Person already approaching at 0.0-2.5s).} \hfill \textbf{Score:} 0.68
\end{tcolorbox}
\textbf{Analysis:} The refinement substantially improves the internal verifier score from 0.0 to 0.68, showing that the localized edits correct most identified failures. However, despite the agent adding explicit bounding language ("only after 10.0 seconds", "remaining at a distance"), the targeted absolute-time-window check still fails: the event ordering itself is now correct, but the underlying video generation model does not yet ground actions to explicit time bounds. This illustrates both the effectiveness of feedback-driven refinement and the remaining \textbf{temporal grounding limits} of current video models.

\vspace{2em}

\subsubsection{Case 4: Reference-Frame Motion Trace Refinement}

\begin{tcolorbox}[colback=white, colframe=feedbackcolor, title={\textbf{Feedback That Triggered Refinement} — Reference-Frame Motion Trace}]
\begin{lstlisting}[language=json]
[SceneVerificationFailures]:
- "...completing the circular motion..." @ [7.4, 10.0]: From 7.9s to 10.0s the frames show an empty, static square, so the performer's continued movement behind the viewpoint is not visually verifiable.
\end{lstlisting}
\end{tcolorbox}

\begin{tcolorbox}[colback=white, colframe=spatialcolor, title={\textbf{Prompt Diff} (Action Sequence)}]
\normalsize
\begin{itemize}[leftmargin=*]
\item \textbf{STEP 3:} The performer continues the arc, moving \textcolor{diffaddcolor}{from the front-center} toward the right side of the frame and beginning to curve back toward the midground \textcolor{diffaddcolor}{(5.0s - 7.5s)}.
\item \textbf{STEP 4:} The performer reaches and crosses the right frame boundary (approx. 7.5s), exiting the visible scene while maintaining their walking pace and continuing the circle into the space behind the camera. \textcolor{diffaddcolor}{From 7.9s to 10.0s, the performer is no longer visible in the static square but continues the circular motion behind the camera while maintaining the trumpet playing.}
\end{itemize}
\end{tcolorbox}

\noindent{\normalsize (The STEP 3 edit above addresses an additional item from the full verification pass that is not shown in the excerpt.)}

\begin{tcolorbox}[colback=red!5, colframe=red!50, boxrule=0.5pt, arc=2mm, left=2mm, right=2mm, top=1mm, bottom=1mm]
\normalsize \textbf{Feedback After Refinement:} \textcolor{red!80!black}{Failed (Behind-camera continuation still not visually verifiable).} \hfill \textbf{Score:} 0.65
\end{tcolorbox}
\textbf{Analysis:} The refinement explicitly addressed the "empty square" feedback by mapping the empty visual state to the "behind camera" requirement. However, because the constraint fundamentally requires evaluating an out-of-frame action, the displayed observations cannot verify it. Audio or shadow cues may support
continued activity, but do not by themselves establish a complete behind-camera
orbit.


\definecolor{vidplaincolor}{HTML}{AB5852}
\definecolor{vidourscolor}{HTML}{5C6C70}

\expandafter\def\csname ts-images/video_case_study/1.1_ab_bottle_0_plain_v2_timestrip.png\endcsname{\makebox[\dimexpr\linewidth/6\relax][c]{\footnotesize 0.0\,s}\makebox[\dimexpr\linewidth/6\relax][c]{\footnotesize 1.0\,s}\makebox[\dimexpr\linewidth/6\relax][c]{\footnotesize 1.5\,s}\makebox[\dimexpr\linewidth/6\relax][c]{\footnotesize 2.5\,s}\makebox[\dimexpr\linewidth/6\relax][c]{\footnotesize 7.0\,s}\makebox[\dimexpr\linewidth/6\relax][c]{\footnotesize 9.9\,s}}
\expandafter\def\csname ts-images/video_case_study/1.1_ab_bottle_0_ours_v2_timestrip.png\endcsname{\makebox[\dimexpr\linewidth/6\relax][c]{\footnotesize 0.0\,s}\makebox[\dimexpr\linewidth/6\relax][c]{\footnotesize 2.5\,s}\makebox[\dimexpr\linewidth/6\relax][c]{\footnotesize 3.0\,s}\makebox[\dimexpr\linewidth/6\relax][c]{\footnotesize 5.0\,s}\makebox[\dimexpr\linewidth/6\relax][c]{\footnotesize 7.0\,s}\makebox[\dimexpr\linewidth/6\relax][c]{\footnotesize 9.5\,s}}
\expandafter\def\csname ts-images/video_case_study/1.2_occlusion_robust_3_plain_v2_timestrip.png\endcsname{\makebox[\dimexpr\linewidth/5\relax][c]{\footnotesize 1.0\,s}\makebox[\dimexpr\linewidth/5\relax][c]{\footnotesize 2.5\,s}\makebox[\dimexpr\linewidth/5\relax][c]{\footnotesize 4.5\,s}\makebox[\dimexpr\linewidth/5\relax][c]{\footnotesize 7.0\,s}\makebox[\dimexpr\linewidth/5\relax][c]{\footnotesize 8.6\,s}}
\expandafter\def\csname ts-images/video_case_study/1.2_occlusion_robust_3_ours_v2_timestrip.png\endcsname{\makebox[\dimexpr\linewidth/5\relax][c]{\footnotesize 0.0\,s}\makebox[\dimexpr\linewidth/5\relax][c]{\footnotesize 2.5\,s}\makebox[\dimexpr\linewidth/5\relax][c]{\footnotesize 4.0\,s}\makebox[\dimexpr\linewidth/5\relax][c]{\footnotesize 7.0\,s}\makebox[\dimexpr\linewidth/5\relax][c]{\footnotesize 8.6\,s}}
\expandafter\def\csname ts-images/video_case_study/2.1_gate_machine_1_plain_v2_timestrip.png\endcsname{\makebox[\dimexpr\linewidth/5\relax][c]{\footnotesize 1.0\,s}\makebox[\dimexpr\linewidth/5\relax][c]{\footnotesize 3.0\,s}\makebox[\dimexpr\linewidth/5\relax][c]{\footnotesize 5.0\,s}\makebox[\dimexpr\linewidth/5\relax][c]{\footnotesize 7.0\,s}\makebox[\dimexpr\linewidth/5\relax][c]{\footnotesize 9.9\,s}}
\expandafter\def\csname ts-images/video_case_study/2.1_gate_machine_1_ours_v2_timestrip.png\endcsname{\makebox[\dimexpr\linewidth/5\relax][c]{\footnotesize 1.5\,s}\makebox[\dimexpr\linewidth/5\relax][c]{\footnotesize 3.2\,s}\makebox[\dimexpr\linewidth/5\relax][c]{\footnotesize 5.5\,s}\makebox[\dimexpr\linewidth/5\relax][c]{\footnotesize 7.0\,s}\makebox[\dimexpr\linewidth/5\relax][c]{\footnotesize 9.3\,s}}
\expandafter\def\csname ts-images/video_case_study/2.2_unplug_power_3_plain_v2_timestrip.png\endcsname{\makebox[\dimexpr\linewidth/5\relax][c]{\footnotesize 4.5\,s}\makebox[\dimexpr\linewidth/5\relax][c]{\footnotesize 5.8\,s}\makebox[\dimexpr\linewidth/5\relax][c]{\footnotesize 8.3\,s}\makebox[\dimexpr\linewidth/5\relax][c]{\footnotesize 9.0\,s}\makebox[\dimexpr\linewidth/5\relax][c]{\footnotesize Detail}}
\expandafter\def\csname ts-images/video_case_study/2.2_unplug_power_3_ours_v2_timestrip.png\endcsname{\makebox[\dimexpr\linewidth/5\relax][c]{\footnotesize 4.5\,s}\makebox[\dimexpr\linewidth/5\relax][c]{\footnotesize 5.8\,s}\makebox[\dimexpr\linewidth/5\relax][c]{\footnotesize 7.5\,s}\makebox[\dimexpr\linewidth/5\relax][c]{\footnotesize 9.0\,s}\makebox[\dimexpr\linewidth/5\relax][c]{\footnotesize Detail}}
\expandafter\def\csname ts-images/video_case_study/3.1_pillar_occlusion_3_plain_v2_timestrip.png\endcsname{\makebox[\dimexpr\linewidth/5\relax][c]{\footnotesize 1.0\,s}\makebox[\dimexpr\linewidth/5\relax][c]{\footnotesize 3.0\,s}\makebox[\dimexpr\linewidth/5\relax][c]{\footnotesize 5.0\,s}\makebox[\dimexpr\linewidth/5\relax][c]{\footnotesize 7.0\,s}\makebox[\dimexpr\linewidth/5\relax][c]{\footnotesize 9.0\,s}}
\expandafter\def\csname ts-images/video_case_study/3.1_pillar_occlusion_3_ours_v2_timestrip.png\endcsname{\makebox[\dimexpr\linewidth/5\relax][c]{\footnotesize 1.0\,s}\makebox[\dimexpr\linewidth/5\relax][c]{\footnotesize 3.0\,s}\makebox[\dimexpr\linewidth/5\relax][c]{\footnotesize 5.0\,s}\makebox[\dimexpr\linewidth/5\relax][c]{\footnotesize 7.0\,s}\makebox[\dimexpr\linewidth/5\relax][c]{\footnotesize 9.0\,s}}
\expandafter\def\csname ts-images/video_case_study/3.2_sound_occlusion_2_plain_v2_timestrip.png\endcsname{\makebox[\dimexpr\linewidth/5\relax][c]{\footnotesize 1.0\,s}\makebox[\dimexpr\linewidth/5\relax][c]{\footnotesize 3.0\,s}\makebox[\dimexpr\linewidth/5\relax][c]{\footnotesize 5.0\,s}\makebox[\dimexpr\linewidth/5\relax][c]{\footnotesize 7.0\,s}\makebox[\dimexpr\linewidth/5\relax][c]{\footnotesize 9.0\,s}}
\expandafter\def\csname ts-images/video_case_study/3.2_sound_occlusion_2_ours_v2_timestrip.png\endcsname{\makebox[\dimexpr\linewidth/5\relax][c]{\footnotesize 1.0\,s}\makebox[\dimexpr\linewidth/5\relax][c]{\footnotesize 3.0\,s}\makebox[\dimexpr\linewidth/5\relax][c]{\footnotesize 5.0\,s}\makebox[\dimexpr\linewidth/5\relax][c]{\footnotesize 7.0\,s}\makebox[\dimexpr\linewidth/5\relax][c]{\footnotesize 9.0\,s}}
\expandafter\def\csname ts-images/video_case_study/4.1_drone_orbit_0_plain_v2_timestrip.png\endcsname{\makebox[\dimexpr\linewidth/5\relax][c]{\footnotesize 0.0\,s}\makebox[\dimexpr\linewidth/5\relax][c]{\footnotesize 2.5\,s}\makebox[\dimexpr\linewidth/5\relax][c]{\footnotesize 5.0\,s}\makebox[\dimexpr\linewidth/5\relax][c]{\footnotesize 7.5\,s}\makebox[\dimexpr\linewidth/5\relax][c]{\footnotesize 9.5\,s}}
\expandafter\def\csname ts-images/video_case_study/4.1_drone_orbit_0_ours_v2_timestrip.png\endcsname{\makebox[\dimexpr\linewidth/5\relax][c]{\footnotesize 0.0\,s}\makebox[\dimexpr\linewidth/5\relax][c]{\footnotesize 2.5\,s}\makebox[\dimexpr\linewidth/5\relax][c]{\footnotesize 5.0\,s}\makebox[\dimexpr\linewidth/5\relax][c]{\footnotesize 7.5\,s}\makebox[\dimexpr\linewidth/5\relax][c]{\footnotesize 9.5\,s}}

\newcommand{\timestripcompare}[8]{%
  \vspace{1em}
  \begin{center}
  \begin{tcolorbox}[colback=white, colframe=vidplaincolor, boxrule=0.8pt, arc=1.5mm,
      breakable=false,
      title={\textbf{Plain Prompt} \hfill \textbf{Score: #3}},
      fonttitle=\normalsize, coltitle=white, colbacktitle=vidplaincolor,
      top=2pt, bottom=2pt, left=2pt, right=2pt]
    \includegraphics[width=\linewidth]{#1}
    \par\noindent\csname ts-#1\endcsname
    \vspace{0.3em}
    \normalsize \textit{Video behavior:} #7
  \end{tcolorbox}
  \vspace{0.3em}
  \begin{minipage}{\linewidth}
  \begin{tcolorbox}[colback=white, colframe=vidourscolor, boxrule=0.8pt, arc=1.5mm,
      breakable=false,
      title={\textbf{Ours (\methodn)} \hfill \textbf{Score: #4}},
      fonttitle=\normalsize, coltitle=white, colbacktitle=vidourscolor,
      top=2pt, bottom=2pt, left=2pt, right=2pt]
    \includegraphics[width=\linewidth]{#2}
    \par\noindent\csname ts-#2\endcsname
    \vspace{0.3em}
    \normalsize \textit{Video behavior:} #8
  \end{tcolorbox}
  \par\vspace{0.5em}
  \captionsetup{hypcap=false}
  \captionof{figure}{Timestrip comparison for \texttt{#5}. $\Delta = #6$.}
  \end{minipage}
  \end{center}
  \vspace{1em}
}

\newtcolorbox{vidpromptbox}[2][]{%
  colback=white,
  colframe=#2,
  boxrule=0.8pt,
  arc=1.5mm,
  fonttitle=\normalsize\bfseries,
  coltitle=white,
  colbacktitle=#2,
  top=2pt, bottom=2pt, left=2pt, right=2pt,
  breakable=false,
  #1
}

\section{Video Generation Quality: Plain vs.\ Structured Prompt Comparison}
\label{sec:video_case_study}

This section provides a qualitative comparison of videos generated from \textbf{plain (baseline) prompts} versus \textbf{structured prompts produced by \methodn}.
For each of the seven task families in \benchmarkn, we present an illustrative Plain--SceneAlign pair. The displayed scores are frozen SceneBench scores for Seedance~2.0, using the constraint definitions in Table~\ref{tab:main_results}. These videos are not
the pipeline-trace examples in Appendix~\ref{sec:case_study}; in particular, the structured prompts in Cases~\ref{sec:vid_case_pillar_occlusion} and~\ref{sec:vid_case_drone_orbit} are identical to those in Appendices~\ref{sec:stage1_case2} and~\ref{sec:stage1_case4} but correspond to different generated videos.
Each case is presented as a \emph{timestrip}---a horizontal concatenation of representative frames selected to highlight the key events, with the frame timestamp shown beneath each image---together with the full prompts and a brief analysis identifying the source of the quality gap. The frozen scores are visual-only; audio descriptions in the generated prompts
are not evidence used in these reported scores. These Seedance~2.0 cases are
curated to show how structured specifications alter identifiable failure
modes; several analyses also retain unresolved failures. They illustrate
the mechanisms behind the gains and show which failure modes can remain,
complementing the aggregate results.

\subsection{Case 1: Ordered Interaction Progression}
\label{sec:vid_case_ab_bottle}

\timestripcompare
  {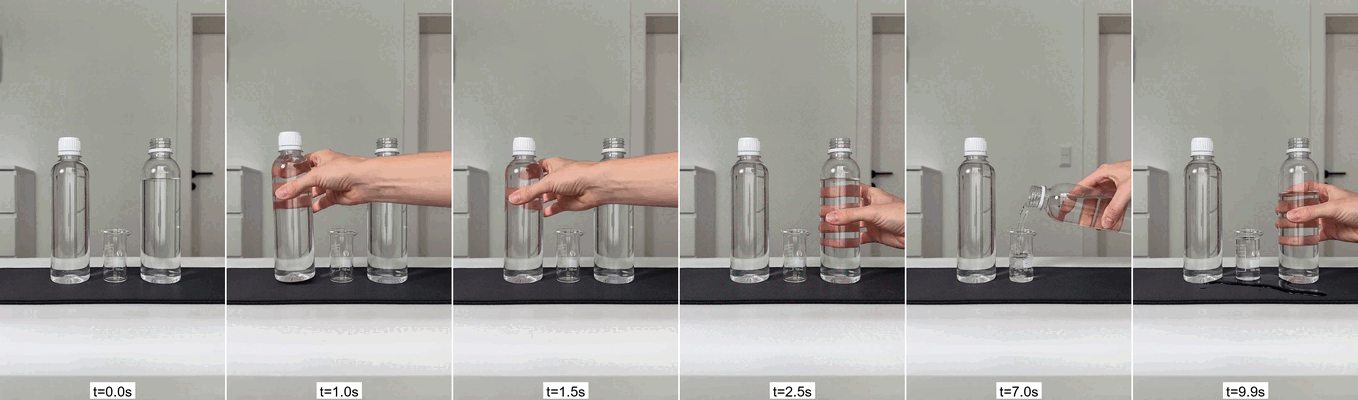}
  {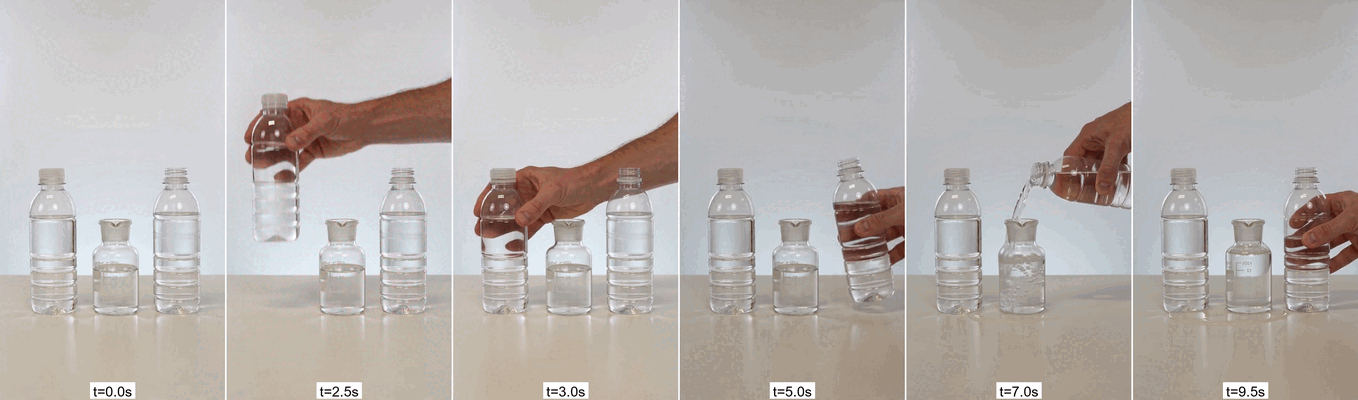}
  {0.26}{0.52}{Ordered Interaction Progression}{+0.26}
  {Hand merely grabs the first bottle and shakes it slightly without lifting it, then proceeds directly to the pouring step with the second bottle.}
  {Hand clearly lifts the first bottle vertically, lowers it back down, then proceeds to pour the second bottle.}

\begin{vidpromptbox}[title={Plain Prompt}]{vidplaincolor}
\normalsize
Static medium shot, eye level, photorealistic, clear focus, bright indoor lighting. Two transparent plastic bottles and one small beaker are on a table. The beaker is smaller than the bottles. A hand enters the frame, picks up one transparent plastic bottle, and puts it back in its original position. The hand then picks up the other transparent plastic bottle and pours clear liquid into the small beaker. The liquid overflows the beaker onto the table. The hand puts the bottle back in its original position.
\end{vidpromptbox}

\begin{vidpromptbox}[title={Ours (\methodn) Prompt}]{vidourscolor}
\normalsize
A static medium shot at an eye-level angle from approximately 2.0 meters away captures a photorealistic bright indoor scene where exactly two transparent plastic bottles and one smaller glass beaker are arranged in a single horizontal row on a neutral table surface. The objects are positioned on a single middle-ground depth plane with the beaker in the center and the bottles on either side, ensuring all items remain 100\% visible and in clear focus without any occlusion or depth drift throughout the entire duration. A human hand enters the frame from the right edge, moves to the first bottle on the left, \textcolor{red}{lifts it vertically approximately 15 to 20 centimeters}, and then \textcolor{red}{lowers it back to its exact starting coordinates} on the table surface before releasing the grasp. \textcolor{red}{Only after the first bottle is stationary and released}, the hand moves to the second bottle on the right, lifts it, and positions its mouth directly over the beaker; the hand tilts the bottle to pour clear liquid until \textcolor{red}{the beaker fills to the rim and the liquid overflows, visibly cascading down the outside of the glass} to pool on the table surface. Finally, the hand tilts the second bottle back to a vertical orientation and \textcolor{red}{returns it to its precise initial pixels on the table} before releasing it, with the camera remaining perfectly still and no audio present.
\end{vidpromptbox}

\textbf{Analysis.}
The plain video shows contact with the first bottle but little visible lifting,
whereas the structured-prompt video visibly lifts and lowers it before proceeding
to the second bottle. The prompt makes lift height, sequencing and overflow
visibility explicit. The frozen evaluator nevertheless assigns $0.52$: it does
not observe overflow or table spill, and reports that bottle A is not returned
to the table at the end; an initial-state auxiliary check also lacks evidence.
The example therefore illustrates improved action specification together with
remaining outcome failures, rather than complete satisfaction.

\vspace{1.5em}
\subsection{Case 2: Occlusion-Robust Identity}
\label{sec:vid_case_occlusion_robust}

\timestripcompare
  {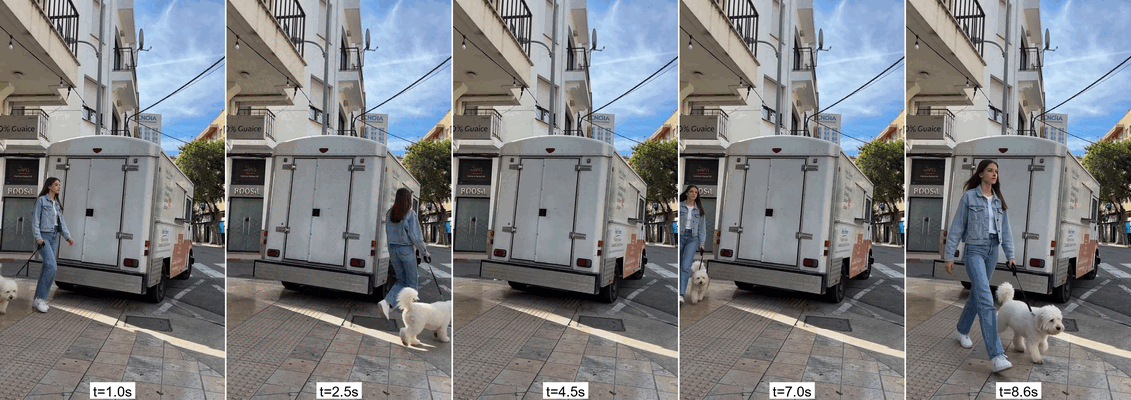}
  {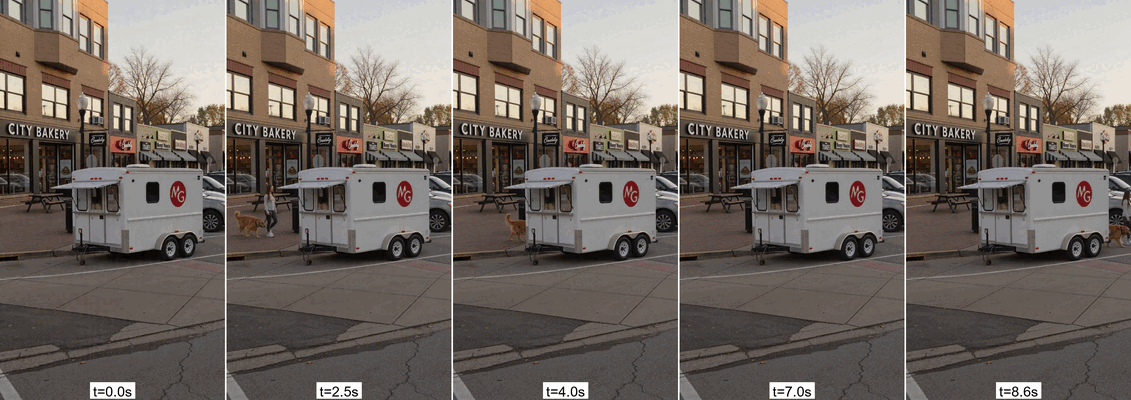}
  {0.28}{0.74}{Occlusion-Robust Identity}{+0.46}
  {Woman circles around the food truck, gets temporarily blocked behind it, and re-emerges from the same left side.}
  {Woman walks behind the truck from the left, is completely occluded by its body, and successfully emerges on the right side.}

\begin{vidpromptbox}[title={Plain Prompt}]{vidplaincolor}
\normalsize
Static street-corner shot, realistic style. A woman walking a dog enters the frame from the left and moves to the right. The woman walking a dog passes behind a parked food truck and disappears briefly. The woman walking a dog reappears on the other side of the food truck, continues to the right, and exits the frame on the right. One continuous take, no cuts, no camera movement. No background music.
\end{vidpromptbox}

\begin{vidpromptbox}[title={Ours (\methodn) Prompt}]{vidourscolor}
\normalsize
A static wide shot of a realistic street corner from \textcolor{red}{a distance of approximately 15 meters} features \textcolor{red}{a parked, opaque food truck centered in the middle ground}, leaving \textcolor{red}{clear visibility corridors on the left and right sides of the frame}; exactly one woman walking a dog enters the frame from the far-left edge at the beginning of the shot and walks at a \textcolor{red}{steady, continuous pace toward the right along a strictly lateral path that remains parallel to the camera plane with no change in depth or vertical position}. As the woman and dog progress, they pass \textcolor{red}{directly behind the food truck, becoming completely occluded by its body for a brief interval} before emerging from the truck's right side; after reappearing, they continue walking across the remaining open sidewalk space and \textcolor{red}{fully exit the frame at the far-right edge} at the end of the ten-second take. The camera remains stationary with no panning, tilting, or zooming, and the scene is captured in a single continuous take with ambient street noise and no background music; no other pedestrians or vehicles are present in the foreground or middle ground.
\end{vidpromptbox}

\textbf{Analysis.}
The plain video reappears on the same side of the truck before crossing in
front of it. The structured prompt explicitly specifies a lateral path, blocker
placement and opposite-side reappearance; the displayed video instead passes
behind the truck and emerges on the right. Its frozen score rises from $0.28$
to $0.74$. The timestrip illustrates the changed occlusion behavior, while the
score records that some checklist conditions remain unsatisfied.

\vspace{1.5em}
\clearpage
\subsection{Case 3: Conditional State Transition}
\label{sec:vid_case_gate_machine}

\timestripcompare
  {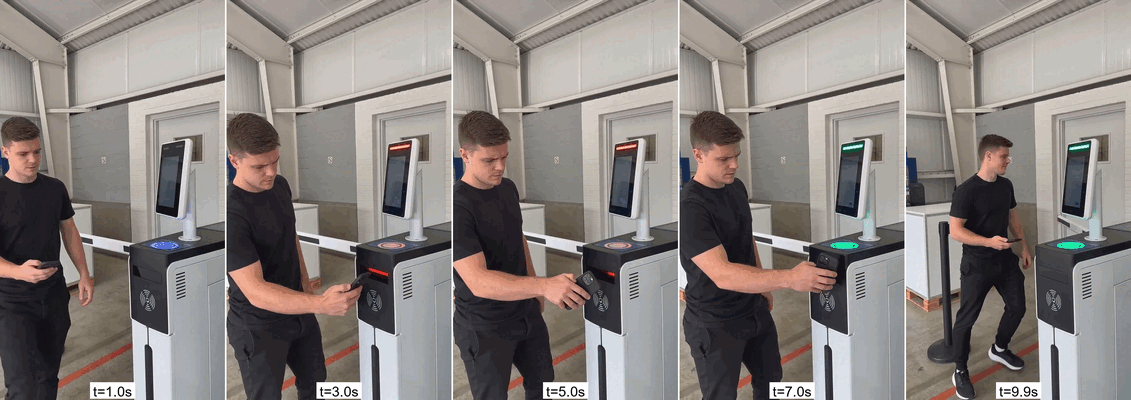}
  {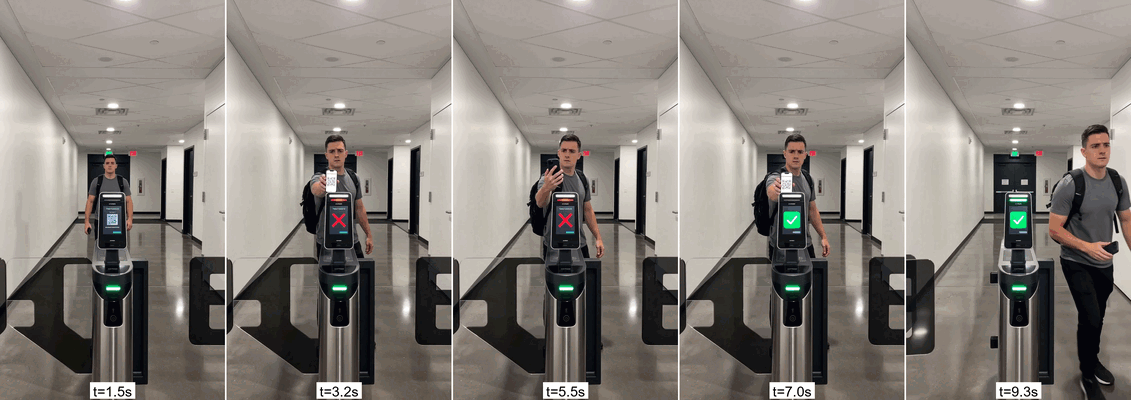}
  {0.46}{0.84}{Conditional State Transition}{+0.38}
  {Person scans phone once and stands still without initiating a distinct second scan; the barrier opens on its own later.}
  {Person performs a clear action with two distinct phone scanning operations (swipe, pause, swipe again), followed by the gate opening.}

\begin{vidpromptbox}[title={Plain Prompt}]{vidplaincolor}
\normalsize
Static medium shot, realistic style, bright indoor lighting. An event venue access gate is in frame. A person walks to the event venue access gate and scans a QR code. The barrier remains closed. The person scans a QR code again. The barrier opens. The person walks through the event venue access gate. One continuous take, no cuts, no camera movement. No background music.
\end{vidpromptbox}

\begin{vidpromptbox}[title={Ours (\methodn) Prompt}]{vidourscolor}
\normalsize
Static medium shot, approximately 4 meters from a single mechanical access gate in a brightly lit indoor event venue corridor, angled slightly diagonal to clearly show the scanner interface and the barrier arm. Exactly one person is visible, starting in the far background and walking directly toward the camera along a depth-oriented path. The person reaches the gate \textcolor{red}{at the 4-second mark} and performs \textcolor{red}{a first scanning gesture with a QR code between 4 and 6 seconds while the barrier remains strictly closed and stationary}. After \textcolor{red}{a brief pause from 6 to 7.5 seconds where the gate REMAINS CLOSED and the person STAYS STATIONARY}, the person performs \textcolor{red}{a distinct second scanning gesture with the QR code from 7.5 to 9 seconds}, during which the barrier MUST STILL REMAIN CLOSED and the person MUST REMAIN STATIONARY. \textcolor{red}{Only after the second scan is fully completed, strictly after the 9-second mark}, does the mechanical barrier move to the open position. The person then walks through the gate into the foreground during the final second of the shot, with the entire sequence captured in one continuous take with no cuts, no camera movement, no background music, and no other people or gates present in the scene.
\end{vidpromptbox}

\textbf{Analysis.}
The structured-prompt video contains two distinct scanning gestures, improving
on the plain video's single gesture. Its $0.84$ frozen score is not a penalty
for missing the prompt's added timestamp windows: the frozen checklist does not
score those windows. Instead, the failed item is that the barrier remains closed
after the first scan; the evaluator reports an open or passable barrier during
approximately $2.5$--$5.5$~s. The example shows improved event coverage while
retaining an ordering failure identified by the fixed benchmark checklist.

\vspace{1.5em}
\subsection{Case 4: Functional State Transition}
\label{sec:vid_case_unplug_power}

\timestripcompare
  {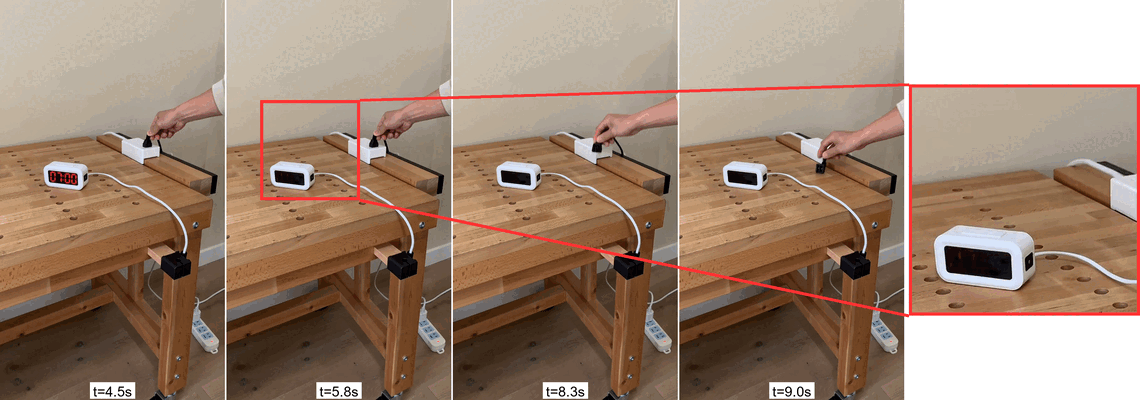}
  {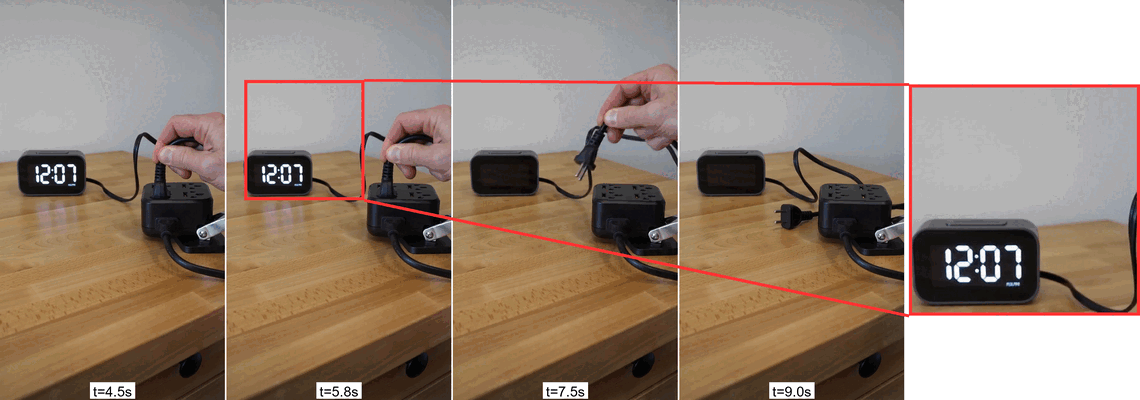}
  {0.53}{1.00}{Functional State Transition}{+0.47}
  {The clock display shuts off prematurely before the person's hand actually extracts the plug from the hub.}
  {The clock display remains on before unplugging and is dark after removal.}

\begin{vidpromptbox}[title={Plain Prompt}]{vidplaincolor}
\normalsize
Static medium shot. A digital alarm clock with its display lit is on a work table, plugged into a clamp-on power hub attached to the work table. A person reaches toward the clamp-on power hub, pulls the plug out and puts it on the work table. Realistic indoor setting, high resolution, one continuous take, no cuts, no camera movement, no background music.
\end{vidpromptbox}

\begin{vidpromptbox}[title={Ours (\methodn) Prompt}]{vidourscolor}
\normalsize
Static medium shot from a distance of approximately 1.5 meters, framed at a 45-degree diagonal angle to the edge of a wooden work table in a realistic indoor setting. The scene FEATURES exactly ONE digital alarm clock with a lit LED display positioned on the left-middle of the table and a SINGLE black power hub clamped firmly to the right edge; the clock is powered by a cord plugged into this hub. In ONE continuous take with no camera movement or cuts, a human hand ENTERS from the right edge of the frame, REACHES toward the power hub, and GRASPS the plug \textcolor{red}{by the 5.0-second mark}. \textcolor{red}{Between 5.0 and 7.0 seconds}, the hand PULLS the plug directly out of the hub socket in a smooth, firm motion, ensuring \textcolor{red}{the prongs are visible the moment they CLEAR the socket} while the hub remains perfectly stationary. \textcolor{red}{The digital clock display must TURN OFF instantly and completely at the exact moment the plug LOSES contact with the hub}, with no delay, flickering, or persistent light. After the 7.0-second mark, the hand MOVES the plug downward and PLACES it on the table surface next to the clock before RELEASING it. The hand, plug, and hub REMAIN fully visible throughout the sequence with no occlusions or hidden intervals, and no other electronics or same-class objects are present in the background.
\end{vidpromptbox}

\textbf{Analysis.}
The plain video shows a dark display while the plug is still connected. The
structured-prompt example preserves the lit display before unplugging and shows
it dark after removal, receiving $1.00$ from the frozen checklist. The selected
frames support the intended ordering, but their temporal spacing cannot establish
exact simultaneity of electrical disconnection and display shutdown. A full
checklist score is the evaluator's recorded outcome, not a guarantee that every
fine-grained physical detail has been verified.

\vspace{1.5em}
\subsection{Case 5: Occluded Motion Topology}
\label{sec:vid_case_pillar_occlusion}

\timestripcompare
  {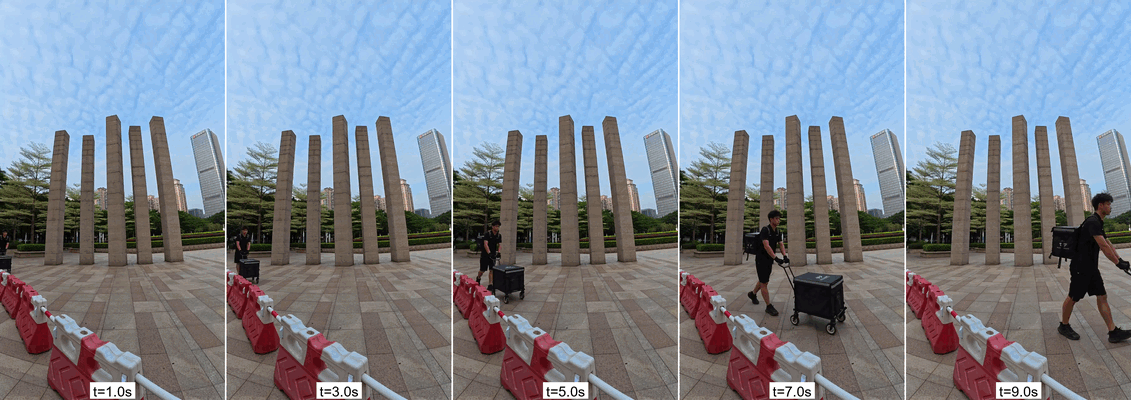}
  {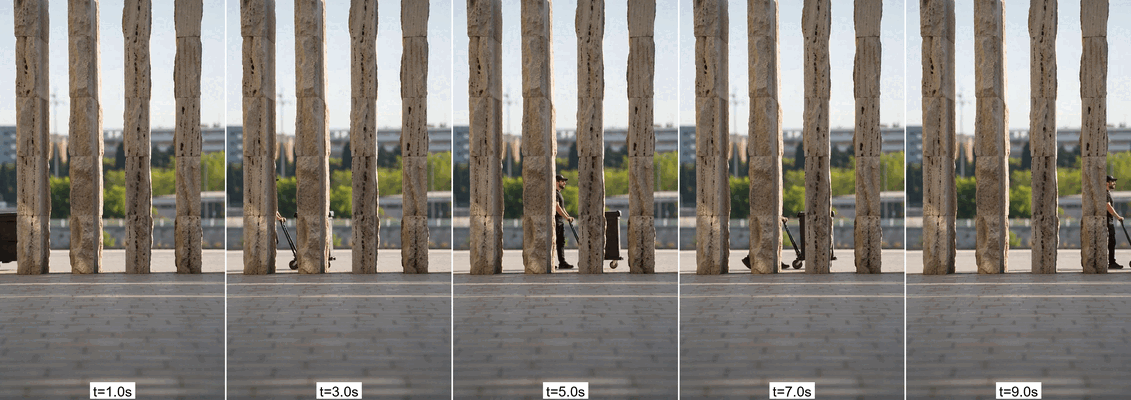}
  {0.33}{1.00}{Occluded Motion Topology}{+0.67}
  {The courier walks entirely in front of the pillars for the whole duration, without generating any occlusion.}
  {The courier passes behind the pillars, with partial visibility in the gaps.}

\begin{vidpromptbox}[title={Plain Prompt}]{vidplaincolor}
\normalsize
Static front-facing wide shot, realistic style, clear focus. There are five stone columns standing side by side. A courier pushing a hand truck walks from left to right, passing behind the row of obstacles. One continuous take, no cuts, no camera movement. No background music.
\end{vidpromptbox}

\begin{vidpromptbox}[title={Ours (\methodn) Prompt}]{vidourscolor}
\normalsize
Static front-facing wide shot from \textcolor{red}{an approximate distance of 12 meters}, realistic style, clear focus. The frame is composed \textcolor{red}{perpendicularly to a row of exactly five standing stone columns} positioned side by side in the foreground and middle ground, with the framing including \textcolor{red}{a clear entry zone to the left of the first column and a clear exit zone to the right of the fifth column}. A courier pushing a hand truck enters from off-screen left and walks in \textcolor{red}{a strictly linear, horizontal trajectory from left to right behind the row of columns at a constant distance from the camera with no depth drift}. The courier and hand truck move at a constant walking pace, passing behind each of the five columns in sequence; \textcolor{red}{the subject follows a specific visibility topology where they are fully visible on the far left, then become completely hidden behind the first column, reappear in the first gap, and continue this alternating sequence of being totally occluded by each column and visible in each gap until they clear the fifth column} and remain fully visible as they walk toward and exit the right edge of the frame. This is one continuous take with no cuts and no camera movement, including no panning, zooming, or tracking; the courier and hand truck must remain a single unit and \textcolor{red}{must never walk in front of the columns}. There is no background music and no audio.
\end{vidpromptbox}

\textbf{Analysis.}
The plain video keeps the courier in front of the columns. The structured
prompt specifies alternating occlusion behind five blockers and the displayed
video shows passage behind them, with partial visibility in the intervening gaps.
The frozen evaluator passes all nine items, including per-column occlusion,
identity, count and start/end position, producing $1.00$. Its checklist allows
partial occlusion, so this score should not be read as proof of the prompt's
stronger requirement that the entire subject be fully hidden at each blocker.

\vspace{1.5em}
\subsection{Case 6: Occluded Scene Topology}
\label{sec:vid_case_sound_occlusion}

\timestripcompare
  {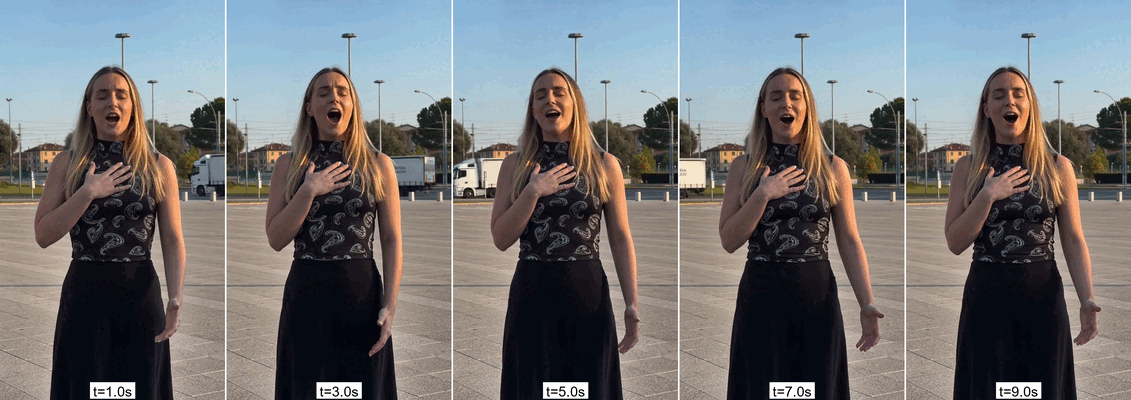}
  {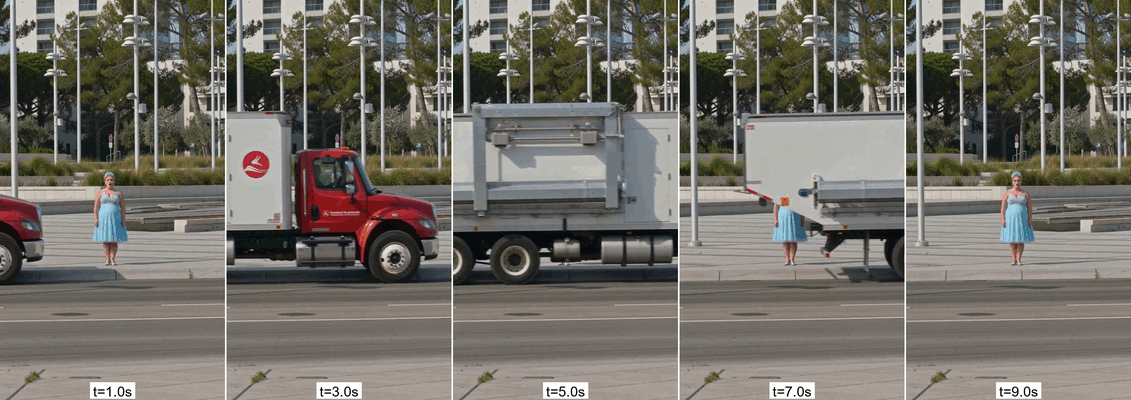}
  {0.20}{1.00}{Occluded Scene Topology}{+0.80}
  {A truck drives past in the background, strictly behind the singer, failing to create any foreground occlusion.}
  {A red truck enters the foreground, fully occluding the singer as it passes, and successfully revealing her as it exits.}

\begin{vidpromptbox}[title={Plain Prompt}]{vidplaincolor}
\normalsize
A woman singing opera in a public square, briefly blocked from view by a large delivery truck. Fixed tripod shot, urban daylight, sharp focus, cinematic composition, no background music.
\end{vidpromptbox}

\begin{vidpromptbox}[title={Ours (\methodn) Prompt}]{vidourscolor}
\normalsize
Wide cinematic shot from a fixed tripod at an approximate distance of 10 meters, centered on a woman standing in the middle of an urban public square during daylight with sharp focus. The woman is stationary and singing opera while \textcolor{red}{a large delivery truck enters the frame from one side and moves horizontally across the foreground on a path strictly parallel to the camera plane}. The truck \textcolor{red}{maintains a constant velocity and does not stop} as it passes between the camera and the woman, creating \textcolor{red}{a full occlusion where the woman becomes completely hidden behind the vehicle}. As the trailing edge of the truck passes her position, \textcolor{red}{the woman is immediately revealed in the exact same spot, outfit, and singing posture, continuing her performance without interruption}. The wide framing ensures \textcolor{red}{ample corridor space on both sides of the woman} for the truck's full approach and complete exit from the frame without any panning, tilting, or zooming. \textcolor{red}{The only audio is the diegetic sound of the woman singing opera, with no background music.}
\end{vidpromptbox}

\textbf{Analysis.}
The plain video places the truck behind the singer, leaving her visible. The
structured prompt explicitly places the truck between the camera and performer;
the corresponding video shows foreground occlusion and subsequent reappearance.
This example has a frozen-score increase of $+0.80$. The $1.00$ score concerns visual occlusion and identity checks.
The prompt's audio requirements are not part of the frozen SceneBench score.

\vspace{1.5em}
\clearpage
\subsection{Case 7: Reference-Frame Motion Trace}
\label{sec:vid_case_drone_orbit}

\timestripcompare
  {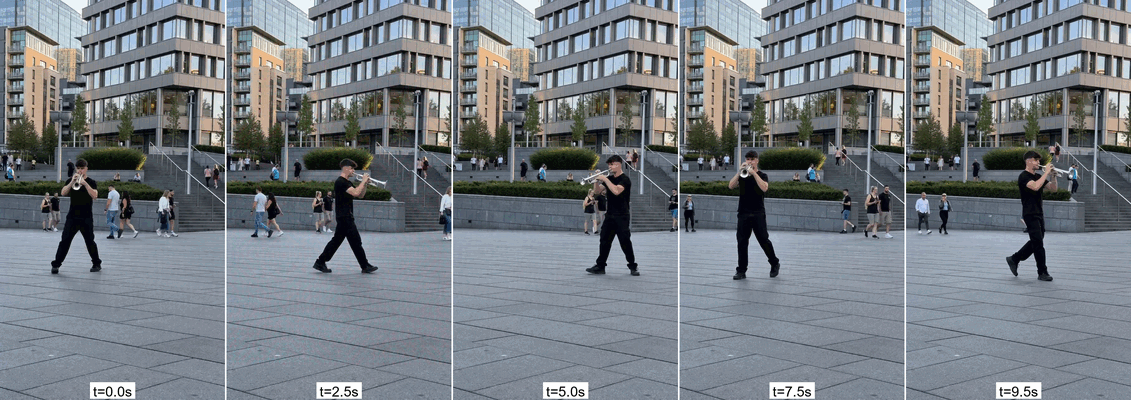}
  {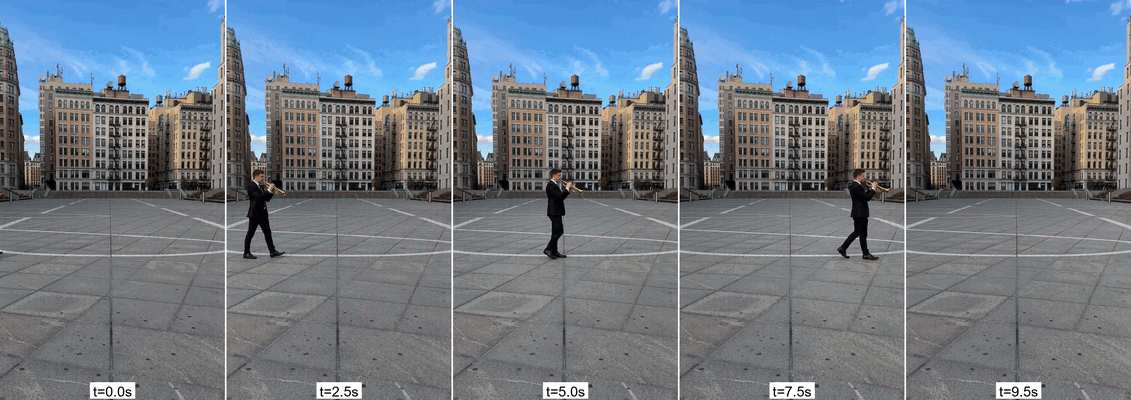}
  {0.52}{1.00}{Reference-Frame Motion Trace}{+0.48}
  {The performer merely spins in circles in place (rotating on their own axis) rather than physically orbiting the camera.}
  {The performer moves through the visible left, front and right regions before exiting.}

\begin{vidpromptbox}[title={Plain Prompt}]{vidplaincolor}
\normalsize
Static camera, bright lighting, deep depth of field, steady frame. In a city square, a street performer playing a loud trumpet moves in a circle around the viewpoint, from left to front to right and behind. No background music.
\end{vidpromptbox}

\begin{vidpromptbox}[title={Ours (\methodn) Prompt}]{vidourscolor}
\normalsize
Wide shot, static camera, approximate distance of 4.0 meters, bright lighting, deep depth of field, steady frame. In a bright city square, a single street performer playing a trumpet is the only person visible, maintaining a constant focal point as they follow \textcolor{red}{a continuous circular arc centered on the viewpoint}. The performer \textcolor{red}{enters the scene from the far left frame boundary}, walking forward along the curved path while playing the trumpet; they \textcolor{red}{reach the front-center of the foreground at their closest approach to the lens} before continuing the arc toward the right and receding toward the midground; finally, \textcolor{red}{the performer crosses the right frame boundary to move into the space physically behind the camera}. The performer maintains \textcolor{red}{a constant radius and a non-linear trajectory} throughout the motion, ensuring \textcolor{red}{no entity swapping or linear side-to-side travel} occurs while the grip on the trumpet and its placement at the mouth remain clearly distinguishable. The only audio is the loud trumpet music played continuously by the performer, \textcolor{red}{reaching its peak volume at the front-center position} with no background music or ambient city square noise. The finger valves on the trumpet must move in perfect synchronization with the audible notes, and the audio must continue without interruption or premature cut-off as the performer exits the frame.
\end{vidpromptbox}

\textbf{Analysis.}
The structured-prompt video moves through visible left, front and right regions
and leaves the frame, whereas the plain example mainly rotates in place.
All seven frozen items pass, yielding $1.00$. Those items test observable region
progression, visibility and final absence; they do not verify the unseen path
behind the camera or a constant-radius three-dimensional orbit. Continuous
trumpet audio, even if present, would establish continued sound rather than the
spatial path. This distinction explains what the example supports under the
visual-only benchmark.

\end{document}